\documentclass{article}

\usepackage{microtype}
\usepackage{graphicx}
\usepackage{subcaption}
\usepackage{booktabs} 
\usepackage{multirow}
\usepackage{hyperref}

\usepackage[preprint]{preprint}
\hypersetup{pdfauthor={Mengxu Ma},pdfsubject={Preprint}}

\usepackage{amsmath}
\usepackage{amssymb}
\usepackage{mathtools}
\usepackage{amsthm}
\usepackage[capitalize,noabbrev]{cleveref}

\theoremstyle{remark}
\newtheorem{remark}{Remark}[section]

\icmltitlerunning{End-to-End Driving via Decoupled Camera-LiDAR World Modeling}

\begin{document}

\twocolumn[
  \icmltitle{End-to-End Driving via Decoupled Camera-LiDAR World Modeling}

  \icmlsetsymbol{equal}{*}

  \begin{icmlauthorlist}
    \icmlauthor{Mengxu Ma}{}
  \end{icmlauthorlist}

  \icmlkeywords{End-to-End Autonomous Driving, World Modeling, Camera-LiDAR Fusion, Safety}

  \vskip 0.3in
]

\printAffiliationsAndNotice{}

\begin{abstract}
Even with 3D LiDAR, end-to-end driving models can fail when minor 2D visual cues such as brake lights are obscured. Across 118 unseen traffic queues, dimming only the lead brake lights (0.24\% of front-camera pixels) drops camera-LiDAR planning scores (PDMS) by 13.6 to 36.8 points despite untouched LiDAR and intact current-frame detection. Single-frame LiDAR lacks velocity cues and pushes training onto brake lights, while tight fusion lets those 2D cues override 3D geometry in future scene representations. We propose ClearDrive, which decouples camera-LiDAR world modeling into a training-time dynamic occupancy head over a 4-frame shared-BEV planner (removed at inference) and an isolated camera-free 4-frame LiDAR branch that holds stationary obstacles fixed across visual degradation. On NAVSIM (ResNet-34), ClearDrive reaches 89.68 PDMS with 36.8\% fewer collisions than WoTE and ranks first across unfiltered city driving logs (85.54 PDMS). Across dimmed brake lights, naturally unlit queues, camera blackout, and rain-snow noise, ClearDrive consistently outperforms strong fusion, diffusion, reinforcement learning, and world-model baselines.
\end{abstract}


\section{Introduction}

End-to-end autonomous driving models map raw sensor inputs directly to future driving trajectories \cite{chitta2022transfuser,hu2023uniad,jiang2023vad}. On real-world driving benchmarks such as NAVSIM \cite{dauner2024navsim}, recent methods have steadily improved planning accuracy using multi-target trajectory scoring \cite{li2024hydramdp,li2025gtrs}, truncated diffusion \cite{liao2025diffusiondrive}, reinforcement learning \cite{zou2025diffusiondrivev2}, and latent world models \cite{li2025wote,gui2026worlddrive}. Despite these different planning heads, most multi-sensor driving systems share one common architectural assumption. They fuse camera images and LiDAR point clouds early into a single shared feature space, and then rely on that fused representation for both future scene prediction and trajectory scoring.

\begin{figure*}[t]
  \centering
  \includegraphics[width=\textwidth]{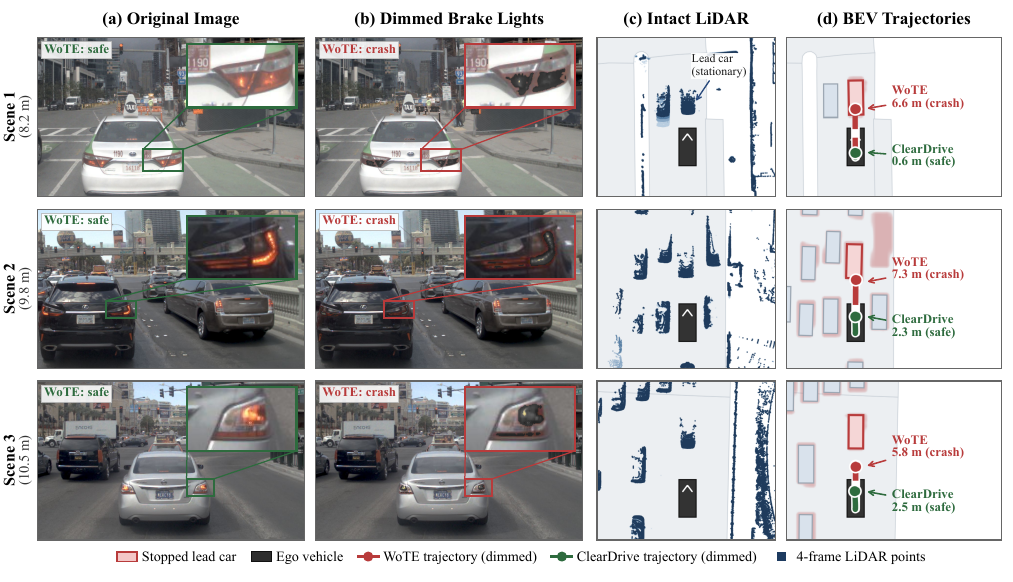}
  \caption{Tight camera-LiDAR fusion lets minor 2D visual changes override 3D geometry. We show three unseen city traffic queues from NAVSIM test logs (lead distances 8.2\,m, 9.8\,m, and 10.5\,m). (a) On original images, WoTE stops safely behind each lead car (insets magnify brake lights). (b) Dimming only the lead brake lights triggers rear-end collisions in WoTE. (c) The untouched 4-frame LiDAR clearly shows each stopped lead car ahead. (d) In BEV under dimmed lights, WoTE drives 5.8--7.3\,m into the stopped car, while ClearDrive stays stopped (0.6--2.5\,m).}
  \label{fig:problem}
\end{figure*}

Combining cameras with LiDAR is widely expected to prevent over-reliance on 2D appearance \cite{codevilla2019exploring}. However, our tests on unfiltered city traffic logs reveal the opposite (\cref{fig:problem}). Across 118 unseen test logs with real traffic queues, dimming 0.24\% of image pixels on the lead car's brake lights lowers the Predictive Driver Model Score (PDMS) of existing camera-LiDAR planners, world models, and RL methods by 13.6 to 36.8 points despite untouched LiDAR, and raises camera-only GTRS-Dense crashes by 12.4$\times$. Dimming an equal body area changes scores by under 1.3 points. Probing WoTE shows that current-frame ($t{=}0$) detection stays intact, yet single-frame LiDAR lacks velocity cues and tight fusion lets missing brake lights mislead future prediction into assuming the car will drive away.

Standard leaderboards hide this failure because filtered splits remove most stationary queues, letting aggressive RL policies \cite{zou2025diffusiondrivev2} score above 90 PDMS while colliding often in real queues. Meanwhile, per-trajectory latent world models \cite{li2025wote} add heavy memory and latency cost without keeping 2D cues from corrupting 3D safety.

Existing driving world models predict both moving traffic and stationary obstacles inside one tightly fused network, which slows inference and lets 2D cues corrupt 3D safety. To break this coupling, we propose ClearDrive, which decouples explicit camera-LiDAR world modeling into two parts. During training, a multimodal multi-step occupancy head predicts future dynamic obstacles and off-road space to supervise a 4-frame shared bird's-eye-view (BEV) cross-attention planner alongside camera dropout and a hard-negative scoring loss. Similar to training-time world-model supervision \cite{li2025law}, this dynamic head transfers motion context into the shared BEV features and can be removed at inference to save 3.51\,ms with matching accuracy. Meanwhile, an isolated camera-free 4-frame LiDAR branch stays active at inference, holding stationary 3D obstacles fixed across the 4\,s horizon through a one-way multiplicative score update that camera changes cannot alter.

Our main contributions are summarized as follows.
\begin{itemize}
  \item We diagnose a cross-architecture failure of tight camera-LiDAR fusion in 118 unseen traffic queues, showing that dimming lead brake lights erodes future obstacle prediction despite intact LiDAR and current-frame detection.
  \item We propose ClearDrive, decoupling world modeling into training-time dynamic occupancy supervision over a shared-BEV planner and an inference-time camera-free LiDAR branch with one-way multiplicative scoring.
  \item Trained without driving-specific pretraining on NAVSIM (ResNet-34), ClearDrive reaches 89.68 PDMS with fewer collisions, lower latency, and 73.6\% less memory than WoTE, prevents brake-light collapse, and stays reliable under sensor stress.
\end{itemize}

\section{Related Work}
\label{sec:related}

\subsection{End-to-End Driving World Models}
Early end-to-end systems unify perception, prediction, and planning on dense or vectorized BEV features \cite{chitta2022transfuser,hu2023uniad,jiang2023vad}. On NAVSIM \cite{dauner2024navsim,cao2025navsimv2}, multimodal planning has advanced via multi-target scoring \cite{li2024hydramdp,li2025gtrs,yao2026drivesuprim}, truncated diffusion \cite{liao2025diffusiondrive}, flow matching \cite{xing2025goalflow}, and RL with self-correction or imitation balance \cite{zou2025diffusiondrivev2,guo2026correctionplanner,zheng2026coirlad}. Recent methods also add world models predicting future latent features \cite{li2025law}, video frames \cite{gui2026worlddrive}, sparse agent rollouts \cite{kim2026safedrive}, parallel future BEV states \cite{zhang2026deepsight}, per-trajectory BEV states \cite{li2025wote}, or dynamic BEV residuals over preserved static features \cite{zhang2026resworld}. However, preserving static features inside tightly fused representations still exposes obstacle safety to camera degradation, while per-trajectory latent rollouts add heavy latency and memory cost. ClearDrive instead decouples explicit physical world modeling into a training-time dynamic occupancy head and an inference-time camera-free static LiDAR branch.

\subsection{Multimodal Fusion Shortcuts}
Multi-sensor models typically fuse cameras and LiDAR early into one shared BEV space \cite{chitta2022transfuser,liu2023bevfusion}, while prior robustness studies target global corruptions, modality loss, or adversarial attacks \cite{hallyburton2022fusion,dong2023robo3d,ge2023metabev,xie2025robobev}. Multimodal learning theory shows that joint training suffers from modality competition \cite{wang2020makes,peng2022ogm,huang2022modality}, while recent work quantifies sensory shortcut dominance \cite{fang2026pid} and introduces decoupled or one-way asymmetric refinement so noisy streams cannot corrupt reliable features \cite{chen2026haf,feng2026monet}, echoing imitation biases such as vision-only brake-light reliance \cite{xu2017end}, camera inertia \cite{codevilla2019exploring}, hidden design biases \cite{jaeger2023hidden}, ego-status shortcuts \cite{li2024egostatus}, causal confusion \cite{dehaan2019causal}, and copycat errors \cite{wen2020copycat,geirhos2020shortcut}. Unlike effect-as-cause dashboard indicators \cite{dehaan2019causal}, lead brake lights are a genuinely predictive visual cue, yet relying on one fragile 2D signal without an independent 3D geometric fallback exposes safety-critical planning to single-point visual failures (\cref{sec:analysis}).

\subsection{Occupancy-Guided Planning}
BEV occupancy provides an explicit geometric basis for safe planning \cite{casas2021mp3,hu2022stp3,zheng2024occworld}. Prior work optimizes over predicted occupancy \cite{hu2023uniad}, scores candidates via BEV world models \cite{li2025wote}, or pairs policies with heuristic LiDAR safety boxes or rule-based filters \cite{vitelli2022safetynet,chitta2022transfuser,dauner2023pdm}, while multi-sweep LiDAR separates static and moving objects \cite{luo2018faf,wu2020motionnet}. ClearDrive learns a camera-free 4-frame LiDAR static branch for per-candidate scoring alongside a shared-BEV planner supervised by a dynamic occupancy head that follows training-time distillation \cite{li2025law} and is pruned at inference.

\section{Analysis of Shared Camera-LiDAR Fusion}
\label{sec:analysis}

\begin{table*}[t]
  \caption{Evaluation on 118 unseen NAVSIM test logs with real traffic queues ($N{=}2{,}571$, LiDAR untouched for all multimodal models). Dimming 0.24\% of lead brake-light pixels causes sharp PDMS drops and collision spikes across four camera-LiDAR models and camera-only GTRS-Dense (VoVNet-99 backbone, V2-99), whereas dimming an equal body area has minimal effect. ClearDrive (\cref{sec:method}) stays stable across all conditions (Seed 2025 shifts $+$0.41 within zero-spanning 95\% CI [$-$0.20, $+$1.09], three-seed mean $-$0.29$\pm$0.53, with crashes moving slightly from 91 to 106 or 3.54\% to 4.12\% vs.\ 1{,}484--1{,}811 for camera-LiDAR baselines; Appendix~\ref{app:seeds}). Best values in bold (using dimmed crashes and smallest $|\Delta|$ for Body $\Delta$).}
  \label{tab:brakelight_118}
  \vskip 0.1in
  \begin{center}
  \begin{footnotesize}
  \setlength{\tabcolsep}{3.6pt}
  \begin{tabular}{lccccccc}
    \toprule
    Method & Paradigm & Original $\uparrow$ & Dimmed ($\Delta$) $\uparrow$ & Crashes (Orig $\to$ Dim) $\downarrow$ & Body $\Delta$ & Dusk $\uparrow$ & Grayscale $\uparrow$ \\
    \midrule
    TransFuser         & Early Fusion    & 58.26 & 29.75 ($-$28.51) & 722 $\to$ 1{,}650     & $-$0.66 & 45.43 & 24.39 \\
    DiffusionDrive     & Diffusion       & 58.99 & 33.65 ($-$25.34) & 605 $\to$ 1{,}474     & $-$0.86 & 32.38 & 34.38 \\
    DiffusionDriveV2   & RL + Diffusion  & 39.33 & 25.75 ($-$13.58) & 1{,}338 $\to$ 1{,}811 & $-$1.30 & 25.01 & 25.93 \\
    GTRS-Dense         & Cam-Only V2-99  & 67.74 & 61.76 ($-$5.98)  & 27 $\to$ 335          & $-$0.07 & 66.26 & 30.71 \\
    WoTE               & BEV World Model & 70.70 & 33.95 ($-$36.75) & 255 $\to$ 1{,}484     & $-$0.40 & 37.96 & 28.03 \\
    \midrule
    ClearDrive (Sec.~4) & Decoupled BEV & \textbf{82.02} & \textbf{82.43} ($+$0.41) & 91 $\to$ \textbf{106} & \textbf{$+$0.03} & \textbf{82.09} & \textbf{82.15} \\
    \bottomrule
  \end{tabular}
  \end{footnotesize}
  \end{center}
  \vskip -0.1in
\end{table*}

We next evaluate camera-LiDAR driving models in real traffic queues across the protocol (\cref{sec:queue_protocol}), cross-model sensitivity (\cref{sec:cross_model}), and future-horizon localization (\cref{sec:horizon_effect}).

\subsection{Traffic-Queue Benchmark}
\label{sec:queue_protocol}

Standard filtered benchmarks under-represent stationary queues. Across all 136 unfiltered NAVSIM test logs (69{,}405 valid frames), 34.0\% are stationary ($v_0 < 0.2$\,m/s) and 30.3\% (21{,}035) are persistent stops, whereas filtered navtrain (103{,}288) and navtest (12{,}146) retain just 14 (0.014\%) and 3 (0.025\%) persistent stops (Appendix~\ref{app:unfiltered}). Scanning all 136 logs yields 15{,}157 frames across 118 logs (86.8\%) where ego is stopped behind a non-red lead car with lit brake lights. We sample $N{=}2{,}571$ frames uniformly across all 118 logs ($\text{stride}{=}6$) and evaluate with the exact single-trajectory PDM scorer, counting a crash when $\text{NC} < 1.0$ (hard crashes $\text{NC} = 0$).

To isolate 2D brake lights while keeping 3D geometry unchanged, we leave LiDAR untouched and test four camera conditions (automated 3D-box projection and redness masking in Appendix~\ref{app:brakelight_mask}), namely (1) \emph{Original}, (2) \emph{Dimmed Brake Lights}, darkening only lead brake-light pixels (0.24\% of front-camera pixels on average), plus inpainting, (3) \emph{Same-Area Body Dimming}, darkening an equal pixel count on the car body, and (4) \emph{Dusk} and \emph{Grayscale}. Unlit brake lights correlate with departure intent, creating tension between visual intent cues and 3D geometric persistence before motion begins, since lamps can also be obscured by faults, handbrakes, glare, dusk, or fog.

\subsection{Cross-Model Brake-Light Sensitivity}
\label{sec:cross_model}

\cref{tab:brakelight_118} compares four camera-LiDAR architectures (early fusion, truncated diffusion, RL fine-tuning, BEV world modeling) and camera-only GTRS-Dense. Dimming 0.24\% of lead brake-light pixels lowers camera-LiDAR PDMS by 13.58 to 36.75 points and drives crashes up 5.8$\times$ for WoTE (255 to 1{,}484) and to 1{,}811 for DiffusionDriveV2 (already 1{,}338 on original frames, reflecting its 0.00 score on all 3 persistent-stop frames in navtest). Although camera-only GTRS-Dense shows a smaller PDMS drop ($-$5.98), its safety degrades sharply, with NC dropping 11.98 (98.95 to 86.97), TTC dropping 18.32 (97.94 to 79.62), and crashes jumping 12.4$\times$ (27 to 335). Its PDMS drop is masked because it is overly frozen on original frames (EP 27.08), so false acceleration lifts EP by 8.82 (to 35.90), whereas Grayscale collapses GTRS-Dense to 30.71 PDMS (1{,}593 crashes).

Four checks confirm that this failure stems from brake-light reliance rather than image editing artifacts. First, darkening an equal body area changes PDMS by at most 1.30 points. Second, Telea inpainting yields nearly identical scores (25.04 to 60.00 across baselines; Appendix~\ref{app:brakelight_mask}). Third, in a reverse dusk test keeping only the 0.10\% lead brake lights bright, WoTE immediately recovers from 43.12 to 75.87 PDMS (with similar recoveries on Hydra-MDP and camera-only 4-frame WorldDrive; Appendix~\ref{app:brakelight_six}). Fourth, on 422 completely unmodified frames across 32 test logs where a same-lane stopped lead car naturally has unlit brake lights, baselines still suffer 8.8\% to 19.4\% crash rates (82 crashes for WoTE, 63 for DiffusionDriveV2, 47 for GTRS-Dense; Appendix~\ref{app:brakelight_unlit}).

\subsection{Localizing Future-Horizon Failure}
\label{sec:horizon_effect}

\begin{table}[t]
  \caption{Obstacle recall (\%) decoded from frozen WoTE shared BEV features on 501 stationary queue frames. Current-frame detection ($t{=}0$) is unchanged when brake lights are dimmed, while future obstacle recall drops steadily over the 4\,s horizon.}
  \label{tab:horizon_recall}
  \vskip 0.1in
  \begin{center}
  \begin{small}
  \setlength{\tabcolsep}{3.4pt}
  \begin{tabular}{lcccccc}
    \toprule
    Condition & 0.0\,s & 0.5\,s & 1.0\,s & 2.0\,s & 3.0\,s & 4.0\,s \\
    \midrule
    Original & 83.0 & 76.6 & 69.5 & 63.5 & 58.4 & 54.3 \\
    Dimmed   & 83.0 & 75.4 & 66.9 & 57.2 & 51.0 & 45.5 \\
    \midrule
    $\Delta$ & $+$0.0 & $-$1.2 & $-$2.6 & $-$6.3 & $-$7.4 & $-$8.8 \\
    \bottomrule
  \end{tabular}
  \end{small}
  \end{center}
  \vskip -0.1in
\end{table}

To locate where the failure enters the model, we train a lightweight multi-step occupancy decoder on clean navtrain atop the frozen shared BEV features of WoTE and measure obstacle recall from $t{=}0$ to $4.0$\,s on 501 stationary queue frames (\cref{tab:horizon_recall}). At the current frame ($t{=}0$), recall is unchanged (83.0\% vs.\ 83.0\%), showing that the stopped lead vehicle is still detected. Over future steps, however, recall encoded in the fused BEV drops steadily by 8.8 percentage points at $4.0$\,s (54.3\% to 45.5\%). Missing brake lights therefore do not break current-frame perception; they erode future obstacle representation. As an interventional check on this same occupancy-augmented WoTE probe variant (Appendix~\ref{app:brakelight_horizon}), enforcing $t{=}0$ stationary persistence across the 4.0\,s trajectory horizon cuts dimmed-brake-light collisions from 250 to 12 on the same 501 frames.

Two architectural choices account for this behavior. First, standard models take only a single LiDAR sweep ($t{=}0$), which provides 3D position without object velocity, leaving the network to rely on brake lights to predict whether a stopped car will remain stationary. In real queues, a lead driver often releases the brake pedal shortly before moving, so brake lights act as an early visual cue during joint training even with multi-frame LiDAR. Second, while 4-frame LiDAR and camera dropout provide statistical visual desensitization across moving traffic and adverse weather, statistical augmentation alone leaves residual queue collisions and offers no worst-case guarantee under unseen 2D shifts. These findings motivate ClearDrive (\cref{sec:method}), pairing statistical desensitization in the shared planner with an isolated camera-free 4-frame LiDAR branch that guarantees exact zero-gradient visual invariance for stationary 3D safety.

\section{Method}
\label{sec:method}

\begin{figure*}[t]
  \centering
  \includegraphics[width=\textwidth]{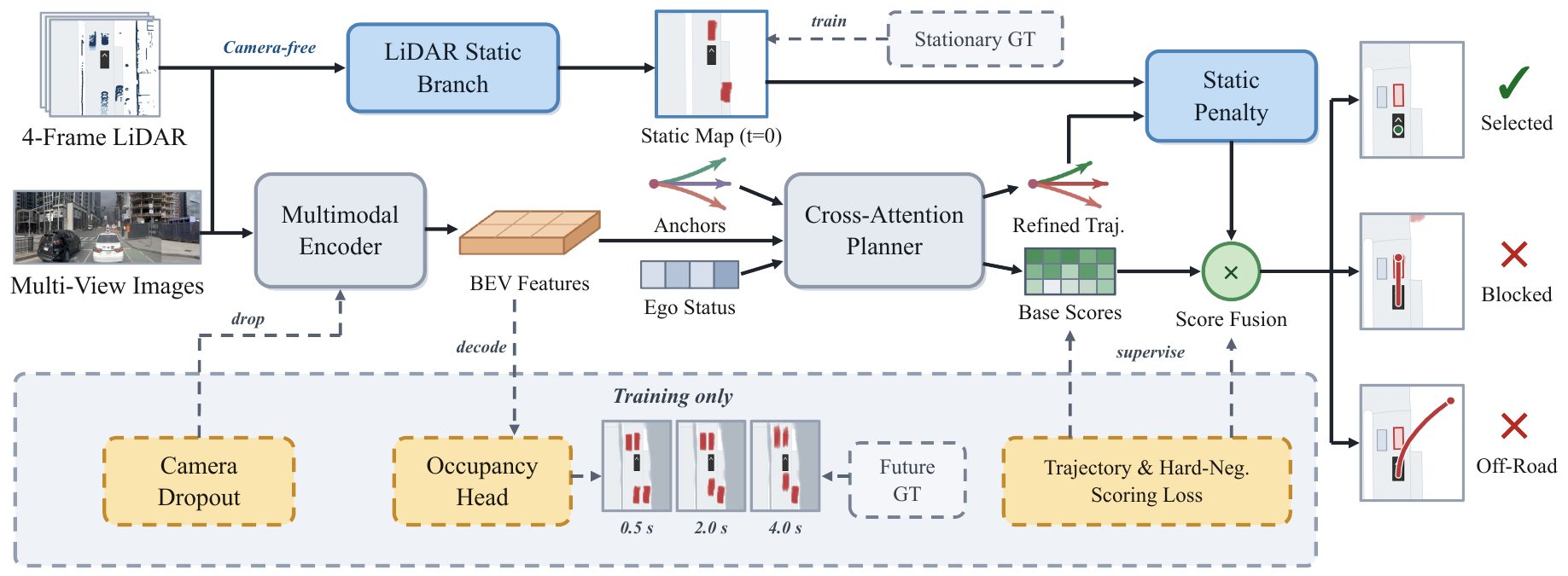}
  \caption{Overview of ClearDrive. A camera-free LiDAR static branch (top, blue) processes 4 ego-aligned LiDAR frames to predict a stationary obstacle map at $t{=}0$ without camera input. In parallel, a shared-BEV planner (middle, gray) fuses multi-view images and 4-frame LiDAR to refine trajectory anchors and predict base scores via a 2-layer cross-attention decoder, without per-trajectory latent world modeling at inference. A training-free static penalty checks each refined trajectory against the camera-free static map and multiplies the base score (green $\times$) so base drivable-area scores and the static penalty jointly reject off-road and statically blocked candidates while selecting a safe trajectory (right). Dashed modules denote training-only supervision (stationary GT at top; camera dropout, multi-step occupancy decoding receiving detached $t{=}0$ pure-LiDAR cues, and hard-negative loss in yellow at bottom) that is removed at inference.}
  \label{fig:architecture}
\end{figure*}

In this section, we present ClearDrive (\cref{fig:architecture}), which splits explicit physical world modeling into training-time dynamic motion prediction (0.5--4.0\,s) and inference-time camera-free stationary persistence (0--4.0\,s) paired with a shared-BEV planner (\cref{sec:planner,sec:static_branch,sec:static_penalty,sec:training}). Both world branches can score candidates at inference (ClearDrive (+Occ.)), yet \cref{sec:efficiency} shows that dynamic occupancy transfers into the shared BEV during training and can be removed at inference with matching accuracy, while the camera-free static branch remains essential.

\subsection{Shared-BEV Cross-Attention Planner}
\label{sec:planner}

Standard driving pipelines feed only the current LiDAR sweep, providing 3D position without velocity. ClearDrive instead stacks 4 ego-aligned historical LiDAR sweeps ($t \in \{-1.5, -1.0, -0.5, 0.0\}\,\text{s}$) into a 4-channel $256 \times 256$ ($64\,\text{m} \times 64\,\text{m}$, $0.25\,\text{m}$ cell) BEV grid $\mathbf{L}_{4\text{f}}$, filtering ground returns ($z > 0.2\,\text{m}$) and capping cell counts at 5 (normalized to $[0,1]$), paired with current multi-view images ($256 \times 1024$) and an 8-dimensional ego status vector $\mathbf{e}$ (command, velocity, acceleration). Following TransFuser \cite{chitta2022transfuser}, a multimodal encoder with an ImageNet-pretrained ResNet-34 image backbone and a 4-channel LiDAR backbone fuses both streams into a BEV pyramid $\mathbf{F}_{\text{bev}}$ ($32 \times 32$) and $64$ BEV tokens $\mathbf{B} \in \mathbb{R}^{64 \times 256}$ ($8 \times 8$ with 2D positional encoding and ego conditioning).

Rather than running a recurrent latent world model per candidate at inference, ClearDrive evaluates all $K{=}256$ K-means anchors $\tau = \{\tau_i\}_{i=1}^K$ directly on shared BEV features. For each candidate $\tau_i$ (8 waypoints over $0.5$--$4.0\,\text{s}$), we sample local features from $\mathbf{F}_{\text{bev}}$ along its waypoints, apply a temporal convolution, and combine them with candidate geometry and ego status into query $\mathbf{q}_i \in \mathbb{R}^{256}$. A 2-layer Transformer cross-attention decoder updates queries against the 64 BEV tokens $\mathbf{B}$, and an offset MLP ($\mathrm{MLP}_{\text{off}}$) refines each anchor as
\begin{equation}
  \tilde{\mathbf{q}}_i = \mathrm{CrossAttn}(\mathbf{q}_i, \mathbf{B}), \quad
  \hat{\tau}_i = \tau_i + \mathrm{MLP}_{\text{off}}(\tilde{\mathbf{q}}_i).
  \label{eq:planner}
\end{equation}
During training, base scores are predicted on fixed anchors with precomputed simulation targets. At inference, we re-query refined trajectories $\hat{\tau}_i$ on the same shared BEV via the weight-shared query and cross-attention decoder to predict imitation $r_{\text{im},i}$ and five simulation scores covering no collision ($p_{\text{NC},i}$), drivable area ($p_{\text{DAC},i}$), progress ($s_{\text{EP},i}$), time-to-collision ($p_{\text{TTC},i}$), and comfort ($s_{\text{Comf},i}$).

\subsection{Camera-Free LiDAR Static Branch}
\label{sec:static_branch}

Parallel to the multimodal encoder, ClearDrive runs a separate lightweight feature pyramid network (FPN) CNN (0.70M parameters) that takes only the 4-frame ego-aligned LiDAR grid $\mathbf{L}_{4\text{f}}$ as input. This branch predicts a $128 \times 128$ stationary-obstacle probability map $\mathbf{M}_{\text{stat}} \in [0, 1]^{128 \times 128}$ at the current frame $t{=}0$ (with an auxiliary all-obstacle map during training). Stationary ground-truth maps are constructed strictly causally from past frames ($t \le 0$) across vehicles, pedestrians, and cyclists with past speed $|v_{\text{past}}| < 0.5$\,m/s (or newly appearing at $t{=}0$).

Because camera images and fused multimodal features never enter this branch, and no weights are shared with the multimodal encoder, $\mathbf{M}_{\text{stat}}$ has exact zero sensitivity ($0.000$) to arbitrary 2D visual perturbations, including brake-light edits, dusk shifts, rain-snow blur, camera blackout, or unseen out-of-distribution shifts beyond training augmentations. Stacking 4 ego-aligned sweeps separates stationary vehicles (whose point returns overlap closely across frames) from moving vehicles (whose returns shift across frames) directly from 3D geometry. On official navtest, this branch reaches 72.1\% IoU and 79.2\% recall on stationary obstacles (79.1\% IoU and 85.5\% recall in the 118 traffic queues; Appendix~\ref{app:impl}), so its downstream barrier applies whenever a stationary obstacle is detected.

\subsection{Decoupled Static Risk Scoring}
\label{sec:static_penalty}

At inference, we check every refined candidate $\hat{\tau}_i = \{(\mathbf{p}_{i,t}, \theta_{i,t})\}_{t=1}^8$ (2D position and heading) against $\mathbf{M}_{\text{stat}}$ via training-free sampling. Using element-wise multiplication $\odot$ and indicator function $\mathbb{I}[\cdot]$, we threshold $\tilde{\mathbf{M}}_{\text{stat}} = \mathbf{M}_{\text{stat}} \odot \mathbb{I}[\mathbf{M}_{\text{stat}} \ge p_{\text{stat}}]$ and let $\rho(\mathbf{p}, \theta) = \mathrm{Top2Mean}(\tilde{\mathbf{M}}_{\text{stat}}(\mathcal{F}(\mathbf{p}, \theta)))$ be the mean of the two largest bilinear samples over the 9-point ($3 \times 3$) ego-vehicle footprint grid $\mathcal{F}(\mathbf{p}, \theta)$. With step weights $w_t{=}1.0$ ($t \le 5$) and $w_t{=}0.5$ ($t \ge 6$), and forward-projected position $\mathbf{p}^{\text{fwd}}_{i,t} = \mathbf{p}_{i,t} + \Delta t_{\text{ttc}}\mathbf{v}_{i,t}$, the static and TTC risks are
\begin{equation}
  \begin{aligned}
    R_{\text{stat},i} &= \max_{1 \le t \le 8} w_t\,\rho(\mathbf{p}_{i,t}, \theta_{i,t}), \\
    R_{\text{ttc},i}  &= \max_{1 \le t \le 8} w_t\,\mathbb{I}[\|\mathbf{v}_{i,t}\| \ge v_{\text{stop}}]\,\rho(\mathbf{p}^{\text{fwd}}_{i,t}, \theta_{i,t}),
  \end{aligned}
  \label{eq:risk_extraction}
\end{equation}
where $\mathbf{v}_{i,t} = (\mathbf{p}_{i,t} - \mathbf{p}_{i,t-1})/0.5$\,s (with $\mathbf{p}_{i,0}{=}\mathbf{0}$) is step velocity, $v_{\text{stop}}{=}0.2$\,m/s, and $\Delta t_{\text{ttc}}{=}0.9$\,s.

We update only the collision and time-to-collision base scores via monotonic multiplication as
\begin{equation}
  \begin{aligned}
    p^{\text{final}}_{\text{NC},i}  &= p_{\text{NC},i}\,(1 - \alpha_{\text{stat}} R_{\text{stat},i}), \\
    p^{\text{final}}_{\text{TTC},i} &= p_{\text{TTC},i}\,(1 - \alpha_{\text{ttc}} R_{\text{ttc},i}),
  \end{aligned}
  \label{eq:static_penalty}
\end{equation}
with default threshold $p_{\text{stat}}{=}0.40$ and penalty strengths $\alpha_{\text{stat}}{=}0.90$ and $\alpha_{\text{ttc}}{=}0.60$, which lie inside a broad flat plateau (Appendix~\ref{app:hyperparam}). Following the NAVSIM log-PDM score \cite{li2024hydramdp,li2025wote},
\begin{equation}
  \begin{aligned}
    S_i =\;& w_1 \log r_{\text{im},i} + w_2 \log p^{\text{final}}_{\text{NC},i} + w_3 \log p_{\text{DAC},i} \\
           &+ w_4 \log\!\left(5\,s_{\text{EP},i} + 5\,p^{\text{final}}_{\text{TTC},i} + 2\,s_{\text{Comf},i}\right),
  \end{aligned}
  \label{eq:final_score}
\end{equation}
with $(w_1, w_2, w_3, w_4) = (0.1, 0.5, 0.5, 1.0)$, and we select $\hat{\tau}_{i^\star}$ maximizing $S_i$. Let $S_i^{\text{base}}$ denote \cref{eq:final_score} with unmodified $(p_{\text{NC},i}, p_{\text{TTC},i})$.

\begin{remark}[Properties of Decoupled Multiplicative Scoring]
\label{rem:decoupled_barrier}
For any fixed 4-frame LiDAR $\mathbf{L}_{4\text{f}}$, arbitrary camera input $\mathbf{I}$, and strictly positive base scores in \cref{eq:final_score}, our scoring update directly satisfies three properties.
\textbf{(i)}~$\partial \mathbf{M}_{\text{stat}} / \partial \mathbf{I} \equiv \mathbf{0}$, so $(R_{\text{stat}}(\hat{\tau}), R_{\text{ttc}}(\hat{\tau}))$ is invariant to arbitrary camera perturbations for any fixed trajectory $\hat{\tau}$.
\textbf{(ii)}~$S_i \le S_i^{\text{base}}$, with equality $S_i = S_i^{\text{base}}$ whenever $R_{\text{stat},i}{=}R_{\text{ttc},i}{=}0$.
\textbf{(iii)}~For any unobstructed candidate $s$ ($R_{\text{stat},s}{=}R_{\text{ttc},s}{=}0$) and blocked candidate $u$ ($R_{\text{stat},u} > 0$), $S_s > S_u$ whenever $S_u^{\text{base}} - S_s^{\text{base}} < w_2 \log((1 - \alpha_{\text{stat}} R_{\text{stat},u})^{-1})$.
\end{remark}
Derivation is in Appendix~\ref{app:impl}. At default $\alpha_{\text{stat}}{=}0.90$ and $w_2{=}0.5$, a fully blocked candidate ($R_{\text{stat},u}{=}1$) incurs a camera-independent barrier of $0.5 \ln 10 \approx 1.15$, counteracting up to a $10\times$ false-safe inflation of $p_{\text{NC},u}$ while leaving unobstructed rankings untouched.

\subsection{Training Supervision}
\label{sec:training}

Three training-only mechanisms strengthen both planning accuracy and robustness without adding inference overhead.

\emph{Camera dropout.} During training, we apply random camera feature dropout and photometric degradations inside the multimodal encoder while keeping LiDAR intact, reducing reliance on 2D appearance across moving and adverse-weather scenes.

\emph{Auxiliary multi-step occupancy supervision.} From the shared BEV pyramid, an auxiliary head (0.78M parameters) predicts 8-step future dynamic obstacle occupancy ($0.5$--$4.0\,\text{s}$) and off-road maps, training the encoder to embed future motion directly into shared BEV features without inference rollout. Together with stationary and all-obstacle supervision at $t{=}0$ for the pure-LiDAR branch, these maps use Focal-Tversky and binary cross-entropy (BCE) plus Dice losses ($\mathcal{L}_{\text{occ}}$). We detach pure-LiDAR outputs before feeding the auxiliary head so no camera gradients reach the static branch, and prune the dynamic head at inference.

\emph{Trajectory and hard-negative scoring loss.} Standard planning supervision ($\mathcal{L}_{\text{traj}}$) combines winner-take-all L1 offset regression, imitation cross-entropy, and BCE over the five simulation scores across all $K{=}256$ anchors. To suppress false-safe outliers that can hijack top-1 selection, for each criterion $c \in \mathcal{C} = \{\text{NC}, \text{DAC}, \text{TTC}\}$ with predicted probability $p_{c,i}$ and binary target $y_{c,i}$, let $\mathcal{P}_c$ and $\mathcal{N}_c$ be the top-ranked safe ($y_{c,i}{=}1$) and unsafe ($y_{c,i}{=}0$) candidates under detached $S_i$. We apply a pairwise margin (with margin $m_c$ and weight $\beta_c$) and hard-negative re-weighted BCE as
\begin{equation}
  \begin{aligned}
    \mathcal{L}^{\text{m}}_c &= \tfrac{1}{|\mathcal{P}_c||\mathcal{N}_c|}\!\sum_{i\in\mathcal{P}_c}\!\sum_{j\in\mathcal{N}_c}\!\max\!\big(0,\, m_c - (p_{c,i} - p_{c,j})\big), \\
    \mathcal{L}_{\text{hn}} &= \sum_{c\in\mathcal{C}} \beta_c\!\left(\mathcal{L}^{\text{m}}_c + 0.5\,\mathcal{L}^{\text{bce}}_c\right) + 0.8\,\mathcal{L}^{\text{m}}_{\text{score}},
  \end{aligned}
  \label{eq:hn_loss}
\end{equation}
where $\mathcal{L}^{\text{bce}}_c$ up-weights $\mathcal{N}_c$ and $\mathcal{L}^{\text{m}}_{\text{score}}$ applies the margin to the combined safety score (full form and weights in Appendix~\ref{app:impl}). $\mathcal{L}_{\text{hn}}$ warms up on base scores in epochs 1--5 and supervises combined scores from epoch 6 onward. The total objective is $\mathcal{L}_{\text{total}} = \mathcal{L}_{\text{traj}} + \mathcal{L}_{\text{occ}} + \mathcal{L}_{\text{hn}}$.

\begin{table*}[t]
  \caption{Main comparison on official NAVSIM navtest (12{,}146 frames), unfiltered 136-log city driving (Unfilt., 7{,}010 frames, stride 10; Appendix~\ref{app:unfiltered}), and 118-log dimmed brake lights (Queue-BL, \cref{tab:brakelight_118}). Top: published literature values. Bottom: unified exact single-trajectory re-evaluation (\cref{sec:exp_setup}) timed on an isolated RTX~4090 (FP32, batch size 1); best unified values in bold. C: Camera; L: LiDAR; R34: ResNet-34; V2-99: VoVNet-99.}
  \label{tab:main_comparison}
  \vskip 0.1in
  \begin{center}
  \begin{footnotesize}
  \setlength{\tabcolsep}{0.6pt}
  \begin{tabular*}{\textwidth}{@{\extracolsep{\fill}}lccccccccccc}
    \toprule
    Method & In./Back. & Param $\downarrow$ & Lat.\ $\downarrow$ & NC $\uparrow$ & DAC $\uparrow$ & EP $\uparrow$ & TTC $\uparrow$ & PDMS $\uparrow$ & Crash $\downarrow$ & Unfilt.\ $\uparrow$ & Queue-BL $\uparrow$ \\
    \midrule
    \multicolumn{12}{l}{\emph{Published on NAVSIM (reported in literature)}} \\
    Human \cite{dauner2024navsim}                 & --       & --    & --    & 100.0 & 100.0 & 87.5 & 100.0 & 94.8 & -- & -- & -- \\
    Ego Status MLP \cite{dauner2024navsim}        & MLP      & --    & --    & 93.0  & 77.3  & 62.8 & 83.6  & 65.6 & -- & -- & -- \\
    UniAD \cite{hu2023uniad}                      & C/R34    & --    & --    & 97.8  & 91.9  & 78.8 & 92.9  & 83.4 & -- & -- & -- \\
    LAW \cite{li2025law}                          & C/R34    & --    & --    & 96.4  & 95.4  & 81.7 & 88.7  & 84.6 & -- & -- & -- \\
    DRAMA \cite{yuan2024drama}                    & C\&L/R34 & --    & --    & 98.0  & 93.1  & 80.1 & 94.8  & 85.5 & -- & -- & -- \\
    Hydra-MDP \cite{li2024hydramdp}               & C\&L/R34 & --    & --    & 98.3  & 96.0  & 78.7 & 94.6  & 86.5 & -- & -- & -- \\
    ResWorld \cite{zhang2026resworld}             & C\&L/R34 & --    & --    & 98.9  & 96.5  & 83.1 & 95.6  & 89.0 & -- & -- & -- \\
    DriveSuprim \cite{yao2026drivesuprim}         & C/R34    & --    & --    & 97.8  & 97.3  & 86.7 & 93.6  & 89.9 & -- & -- & -- \\
    GoalFlow \cite{xing2025goalflow}              & C\&L/V2-99 & --  & --    & 98.4  & 98.3  & 85.0 & 94.6  & 90.3 & -- & -- & -- \\
    \midrule
    \multicolumn{12}{l}{\emph{Unified Exact-Scorer Re-Evaluation (12{,}146 navtest frames, TF32 off, isolated RTX~4090 FP32 latency in ms; see \cref{sec:exp_setup})}} \\
    TransFuser \cite{chitta2022transfuser}        & C\&L/R34 & 56.0M & \textbf{12.6} & 97.78 & 92.07 & 77.10 & 92.75 & 82.77 & 297 & 76.48 & 29.75 \\
    DiffusionDrive \cite{liao2025diffusiondrive}  & C\&L/R34 & 60.7M & 21.3  & 98.19 & 96.24 & 80.78 & 94.71 & 87.45 & 227 & 79.16 & 33.65 \\
    WoTE \cite{li2025wote}                        & C\&L/R34 & 63.9M & 20.9  & 98.53 & 96.83 & 80.68 & 94.88 & 87.80 & 190 & 82.07 & 33.95 \\
    DiffusionDriveV2 \cite{zou2025diffusiondrivev2} & C\&L/R34 & 93.2M & 27.4 & 98.35 & 97.87 & \textbf{86.32} & 94.32 & \textbf{90.47} & 205 & 75.64 & 25.75 \\
    GTRS-Dense (16k) \cite{li2025gtrs}            & C/V2-99  & 83.0M & 107.8 & 98.86 & \textbf{98.95} & 82.78 & 95.78 & 90.25 & 140 & 82.73 & 61.76 \\
    \midrule
    ClearDrive (Ours)                             & C\&L/R34 & \textbf{55.9M} & 17.0 & \textbf{99.07} & 97.46 & 83.15 & \textbf{95.86} & 89.68 & \textbf{120} & \textbf{85.54} & \textbf{82.43} \\
    \bottomrule
  \end{tabular*}
  \end{footnotesize}
  \end{center}
  \vskip -0.1in
\end{table*}

\section{Experiments}
\label{sec:experiments}

\subsection{Experimental Setup}
\label{sec:exp_setup}

We train ClearDrive without driving pretraining on navtrain \cite{dauner2024navsim} (103{,}288 scenes, 4-frame ego-aligned LiDAR) and test on official navtest (12{,}146 scenes, 136 unseen logs), initializing only ResNet-34 from ImageNet-1K. Training runs 30 epochs (batch size 96, AdamW, cosine decay from $1.5{\times}10^{-4}$ for ResNet-34 and $3.0{\times}10^{-4}$ for new modules, 1.5-epoch warmup). Unified evaluations use deterministic FP32 (TF32 off), match standalone official pdm\_score to exact zero error, and fix cross-proposal coupling in batched pdm\_scorer.py for multi-candidate scoring (Appendix~\ref{app:exact_scorer}).

Alongside 118-log Queue-BL (\cref{sec:analysis}), we test three stress conditions on 2{,}000 navtest scenes, namely \emph{Camera Blackout} (zeroed cameras, intact LiDAR), \emph{LiDAR -50\%} (50\% random dropout, clean cameras), and \emph{Rain-Snow} (fog and blur, 30\% LiDAR dropout, 2\% scatter noise). Across all $512{,}000$ candidates ($2{,}000 \times 256$), we measure AUROC, Brier score, and false-safe rate ($p_{\text{NC}} > 0.90$ on collisions).

\subsection{Main Planning Results}
\label{sec:main_results}

\begin{table}[t]
  \caption{Adverse-sensor stress on 2{,}000 navtest frames (PDMS~$\uparrow$, crashes in parentheses; three-seed mean for ClearDrive, per-seed in Appendix~\ref{app:seeds}; GTRS-Dense is camera-only).}
  \label{tab:adverse_stress}
  \vskip 0.1in
  \begin{center}
  \begin{footnotesize}
  \setlength{\tabcolsep}{1.5pt}
  \begin{tabular*}{\columnwidth}{@{\extracolsep{\fill}}lcccc}
    \toprule
    Method & Clean & Blackout & LiDAR-50 & Rain-Snow \\
    \midrule
    TransFuser         & 82.8 & 67.3 (207) & 81.0 (54)  & 56.1 (305) \\
    DiffusionDrive     & 87.4 & 72.8 (217) & 86.6 (40)  & 70.6 (214) \\
    WoTE               & 87.7 & 77.8 (50)  & 87.2 (30)  & 75.5 (79)  \\
    DiffusionDriveV2   & 90.7 & 78.6 (115) & \textbf{89.6} (31) & 74.8 (126) \\
    GTRS-Dense         & \textbf{90.8} & 51.4 (376) & N/A        & 66.9 (251) \\
    \midrule
    ClearDrive (Ours)  & 89.7 & \textbf{85.7} (\textbf{44.3}) & 87.8 (\textbf{27.3}) & \textbf{82.7} (\textbf{60.3}) \\
    \bottomrule
  \end{tabular*}
  \end{footnotesize}
  \end{center}
  \vskip -0.1in
\end{table}

\cref{tab:main_comparison} compares ClearDrive against published baselines and unified exact-scorer re-evaluations. On navtest (12{,}146 frames), ClearDrive reaches 89.68 PDMS (89.66$\pm$0.02 across three seeds; Appendix~\ref{app:seeds}) with the fewest parameters (55.9M) and fastest multi-trajectory inference (17.0\,ms), beating TransFuser (+6.91), DiffusionDrive (+2.23), and WoTE (+1.88) while cutting collisions 36.8\% vs.\ WoTE (120 vs.\ 190). While clean navtest PDMS trails larger DiffusionDriveV2 (90.47) and GTRS-Dense (90.25) by 0.57--0.79 points, ClearDrive cuts collisions 41.5\% and 14.3\%, runs 1.62$\times$ and 6.36$\times$ faster, and leads on NC (99.07), TTC (95.86), and Queue-BL (82.43). On unfiltered 136-log city driving (7{,}010 frames with the real 34.1\% stationary share; Appendix~\ref{app:unfiltered}), ClearDrive ranks first at 85.54 PDMS (85.55$\pm$0.16 over three seeds), beating GTRS-Dense (+2.81, trading 164 vs.\ 106 crashes for $+$10.09 EP at 77.63 vs.\ 67.54), WoTE (+3.47), and DiffusionDriveV2 (+9.90, dropping to 75.64 with 1{,}002 crashes). Static checking preserves responsive departures on navtest lead ($n{=}263$, 95.38 PDMS, 0 crashes, 8.17\,m vs.\ 8.22\,m human) and ego departures ($n{=}581$, 94.26, 0 crashes, 8.43\,m vs.\ 8.30\,m), shifting navtest EP by $-$0.02 and 118-log lead-departure PDMS by $-$1.24 while cutting crashes 9 to 7 (Appendix~\ref{app:depart}), while moving-vehicle false positives ($v \ge 0.5$\,m/s) alter only 0.21\% of scenes (26 frames, 0 crashes, $<$0.011 PDMS; Appendix~\ref{app:fp}).

\begin{table*}[t]
  \caption{Component ablations (top, 30 epochs on 103{,}288 scenes without driving pretraining under matched Seed 2025 for controlled comparison, three-seed means in \cref{tab:adverse_stress} and Appendix~\ref{app:seeds}; best bold) and zero-retraining plug-in transfer of our frozen 0.70M static branch onto official WoTE and DiffusionDriveV2 (DDv2) checkpoints (bottom; Appendix~\ref{app:plugin}).}
  \label{tab:ablation}
  \vskip 0.1in
  \begin{center}
  \begin{footnotesize}
  \setlength{\tabcolsep}{3.4pt}
  \begin{tabular}{lccccccc}
    \toprule
    Variant & navtest $\uparrow$ & Crashes $\downarrow$ & BL Dim ($\Delta$) $\uparrow$ & Blackout $\uparrow$ & Rain-Snow $\uparrow$ & AUROC $\uparrow$ & False-Safe $\downarrow$ \\
    \midrule
    Plain 1f Cross-Attn (A0)          & 88.93 & 214 & 32.81 ($-$32.00) & 77.60 & 77.68 & 0.946 & 12.8\% \\
    w/o 4-Frame LiDAR (A1, 1f only)   & 88.45 & 182 & 55.74 ($-$11.20) & 85.62 & 81.62 & 0.949 & 9.3\%  \\
    w/o Camera Dropout (A2)           & \textbf{90.07} & 123 & \textbf{83.32} ($+$0.31) & 82.76 & 77.17 & 0.955 & 9.8\%  \\
    w/o Aux.\ Occupancy (A3)          & 89.44 & 146 & 81.14 ($-$0.11)  & 84.77 & 82.64 & 0.954 & \textbf{9.0\%}  \\
    w/o Hard-Negative Loss (A4)       & 89.55 & 127 & 80.75 ($+$0.41)  & 86.44 & \textbf{83.99} & \textbf{0.956} & 10.3\% \\
    w/o Static Penalty (Base Only)    & 89.61 & 130 & 71.00 ($-$1.60)  & 87.89 & 83.77 & 0.952 & 11.3\% \\
    ClearDrive (Full)                 & 89.68 & \textbf{120} & 82.43 ($+$0.41)  & \textbf{87.96} & 83.91 & 0.952 & 10.5\% \\
    \midrule
    WoTE + Static Branch (Plug-in)    & 88.14 & 156 & 65.78 ($-$15.89) & 78.38 & 76.51 & -- & -- \\
    DDv2 + Static Branch (Plug-in)    & 90.77 & 173 & 68.07 ($-$7.31)  & 79.61 & 75.67 & -- & -- \\
    \bottomrule
  \end{tabular}
  \end{footnotesize}
  \end{center}
  \vskip -0.1in
\end{table*}

\cref{tab:adverse_stress} tests sensor stress on 2{,}000 navtest frames (with Queue-BL in \cref{tab:brakelight_118}, where ClearDrive leads by 20.7--56.7 points). Under blackout, ClearDrive averages 85.7$\pm$2.5 PDMS (44.3 crashes; 88.0 on Seed 2025), beating baselines by 7.1--34.3 points. On 50\% LiDAR dropout, it averages 87.8 with fewest crashes (27.3 vs.\ 30--54 for LiDAR baselines). Under rain-snow noise, it averages 82.7$\pm$1.2 (60.3 crashes), leading baselines by 7.2--26.6 points. On unmodified real slices, ClearDrive beats GTRS-Dense on the darkest 10\% logs (88.15 vs.\ 87.40; 13 vs.\ 21--28 crashes; Appendix~\ref{app:dark10}) and leads all models on 422 naturally unlit lead queues (68.55 PDMS, 16 crashes or 3.79\%, down 57--81\% vs.\ baselines; Appendix~\ref{app:brakelight_unlit}).

\subsection{Ablation Study}
\label{sec:ablation}

\cref{tab:ablation} isolates each component over 30 epochs without driving pretraining on all 103{,}288 scenes. A plain 1-frame cross-attention baseline (A0) reaches 88.93 PDMS with 214 crashes (worse than WoTE's 190) and collapses to 32.81 (1{,}533 crashes) under dimmed brake lights. Single-frame LiDAR (A1) cuts 118-log stationary IoU from 79.1\% to 66.0\%, raising collisions to 182 and dropping dimmed PDMS to 55.74 ($-$11.20). Dropping auxiliary occupancy (A3) raises collisions from 120 to 146 (+21.7\%, well beyond the $\pm$5.4 three-seed spread) and lowers dimmed PDMS to 81.14, confirming zero-inference-cost gains from training-time world modeling. Dropping hard-negative loss (A4) raises collisions to 127 and lowers dimmed PDMS to 80.75 (over 2$\sigma$ below the three-seed mean 82.32$\pm$0.77); A3/A4 blackout shifts lie within seed variance (Appendix~\ref{app:seeds}).

Comparing A2 (w/o camera dropout) and Base Only (w/o static penalty) separates the two sources of queue gains. Unpenalized 4-frame A2 still drops 12.35 points on dimmed brake lights (77.76 to 65.41, 440 crashes; Appendix~\ref{app:seeds}); adding static checking protects queues (83.32, 140 crashes) and lifts navtest to 90.07 (a mild clean-vs.-all-weather trade-off), yet blackout drops 5.20 (82.76) and rain-snow 6.74 (77.17). Conversely, 4-frame plus camera-dropout training (Base Only) preserves blackout (87.89) and rain-snow (83.77) and compresses the dimming drop to $-$1.60 (72.60 to 71.00), while the static branch resolves clean-queue creeping (72.60 to 82.02, crashes 291 to 91) and lifts dimmed PDMS to 82.43 (106 vs.\ 351).

Plugging our frozen 0.70M static branch into official WoTE and DiffusionDriveV2 (DDv2) checkpoints confirms both generality and the need for full decoupling (\cref{tab:ablation}, bottom; Appendix~\ref{app:plugin}). Without retraining, it lifts navtest PDMS to 88.14 (+0.34, crashes 190 to 156) for WoTE and 90.77 (+0.30, crashes 205 to 173) for DDv2, boosting dimmed PDMS by 31.83 and 42.32 at 1.1--2.0\,ms extra latency. Yet both still drop 7.31--15.89 on dimmed lights (65.78 and 68.07, below Base Only at 71.00), trail by 7.4--9.6 on blackout and rain-snow, and incur 30--44\% more navtest crashes at 1.30--1.73$\times$ higher latency. Auditing all 2{,}571 dimmed frames confirms \cref{rem:decoupled_barrier}(iii), as 70.9\% of WoTE+Static crashes (454 of 640) breach the static barrier via inflated base scores (median $\Delta S^{\text{base}}{=}{+}0.33$, 61.6\% exceeding $B_u$), while ClearDrive shifts median $\Delta S^{\text{base}}$ to $-$0.22 and cuts breaches 3.3$\times$ to 18.8\% (Appendix~\ref{app:barrier}).

\subsection{Runtime and Calibration}
\label{sec:efficiency}

\begin{table}[t]
  \caption{Isolated RTX~4090 inference (FP32, batch size 1, 100 warmup + 300 runs, std $\le 1.2$\,ms; Lat.\ in ms, VRAM in MiB) and 512k-trajectory calibration. FS: False-Safe rate ($p_{\text{NC}} > 0.90$ on crashes).}
  \label{tab:efficiency}
  \vskip 0.1in
  \begin{center}
  \begin{footnotesize}
  \setlength{\tabcolsep}{0.8pt}
  \begin{tabular*}{\columnwidth}{@{\extracolsep{\fill}}lcccccc}
    \toprule
    Method & Param & Lat. & VRAM & AUROC & Brier & FS \\
    \midrule
    TransFuser         & 56.0M & \textbf{12.58} & 263.6 & --    & --    & --     \\
    DiffusionDrive     & 60.7M & 21.29 & 281.7 & --    & --    & --     \\
    DiffusionDriveV2   & 93.2M & 27.40 & 433.6 & --    & --    & --     \\
    GTRS-Dense         & 83.0M & 107.76 & 884.6 & --    & --    & --     \\
    WoTE               & 63.9M & 20.90 & 994.4 & 0.929 & 0.101 & 11.7\% \\
    ClearDrive (+Occ.) & 56.6M & 20.46 & 265.7 & 0.949 & 0.081 & \textbf{9.3\%} \\
    ClearDrive (Ours)  & \textbf{55.9M} & 16.95 & \textbf{262.7} & \textbf{0.952} & \textbf{0.079} & 10.5\% \\
    \bottomrule
  \end{tabular*}
  \end{footnotesize}
  \end{center}
  \vskip -0.1in
\end{table}

\cref{tab:efficiency} compares isolated RTX~4090 runtime across all six models and 512k-trajectory calibration against WoTE. ClearDrive uses the fewest parameters (55.9M) and lowest peak memory (262.7\,MiB, $-$73.6\% vs.\ WoTE and $-$70.3\% vs.\ GTRS-Dense). At 16.95\,ms (59.0\,FPS), it is the fastest multi-trajectory planner, cutting latency by 18.9\% vs.\ WoTE, 20.4\% vs.\ DiffusionDrive, 38.1\% vs.\ DiffusionDriveV2, and 6.36$\times$ vs.\ GTRS-Dense. Pruning the dynamic head saves 3.51\,ms over ClearDrive (+Occ.) (20.46\,ms, 89.66 PDMS, 120 crashes) with matching navtest accuracy (89.68, same 120 crashes), confirming that dynamic supervision transfers into the shared BEV while the static branch stays essential. ClearDrive also improves AUROC (0.952 vs.\ 0.929), Brier (0.079 vs.\ 0.101), and false-safe rate (10.5\%, or 9.3\% with occupancy, vs.\ 11.7\%).

\section{Conclusion}
\label{sec:conclusion}

We showed that shared camera-LiDAR fusion and single-frame LiDAR leave planners, world models, and RL policies vulnerable to obscured brake lights despite intact LiDAR and current-frame detection. ClearDrive decouples world modeling into training-time dynamic occupancy supervision over a 4-frame shared-BEV planner and an inference-time camera-free LiDAR static branch with one-way multiplicative scoring, lowering collisions, latency, and memory across NAVSIM, 118 unseen queues, unfiltered logs, and sensor stress. Limitations include dynamic crossing interactions, obstacles beyond $\pm$32\,m, the static branch's 79.2\% recall ceiling on navtest, severe LiDAR degradation, and offline non-reactive evaluation, motivating future pseudo-simulation and closed-loop testing. Code, weights, and our 118-log benchmark will be released upon publication.


\newpage
\section*{Impact Statement}
This work identifies a failure mode in multi-sensor end-to-end driving models where minor 2D visual changes override intact 3D geometry, and proposes a decoupled architecture that improves obstacle safety under degraded lighting and sensor noise. While stronger sensor robustness supports safer autonomous driving, offline evaluation on recorded logs does not replace closed-loop testing, hardware redundancy, or safety certification.

\bibliography{cleardrive}
\bibliographystyle{preprint}

\newpage
\appendix
\onecolumn

\section{Implementation Details}
\label{app:impl}

\subsection{Model and Training Setup}

\cref{tab:app_params_hparams} lists the exact parameter distribution of ClearDrive alongside all training hyperparameters used in our 30-epoch runs without driving-specific pretraining on navtrain. The image backbone uses only standard ImageNet-1K ResNet-34 weights, while the 4-frame LiDAR encoder, BEV fusion layers, camera-free static branch, auxiliary occupancy head, and 2-layer cross-attention planner are initialized from scratch. At inference, the 0.78M-parameter auxiliary occupancy head is removed, leaving 55.86M active parameters (12.6\% fewer than WoTE's 63.91M); when retained in ClearDrive (+Occ.) (\cref{tab:efficiency}), it additionally extracts 9-point footprint risks $R_{\text{off}}$ and $R_{\text{dyn}}$ from the off-road and 8-step dynamic maps and multiplies $p_{\text{DAC}}$ by $(1 - 0.90\,R_{\text{off}})$ and $p_{\text{NC}}$ by $(1 - 0.50\,R_{\text{dyn}})$. On the full navtest split (12{,}146 scenes), the camera-free 4-frame LiDAR branch achieves 75.11\% IoU (82.10\% recall, 89.82\% precision) on all current-frame obstacles and 72.12\% IoU (79.17\% recall, 89.02\% precision) on stationary obstacles, with exact zero maximum output difference under zeroed or random camera inputs. During training, the auxiliary head reaches 93.44\% IoU on off-road masks and 54.78\% mean IoU across the 8 future steps (69.49\% at 0.5\,s to 44.61\% at 4.0\,s). In \cref{sec:static_penalty}, the 9-point footprint grid $\mathcal{F}(\mathbf{p}, \theta)$ uniformly spans the official nuPlan Chrysler Pacifica vehicle geometry in the rear-axle ego frame ($x \in [-1.127, 4.049]$\,m, $y \in [-1.1485, 1.1485]$\,m, total size $5.176 \times 2.297$\,m), and all probability terms inside \cref{eq:final_score} are clamped below at $\epsilon{=}10^{-6}$ for numerical stability.

\begin{table}[htbp]
  \caption{ClearDrive parameter breakdown (left; totals reflect exact unrounded counts) and training configuration (right). All camera dropout and photometric augmentations operate globally or on random patches without brake-light masks or 3D box supervision.}
  \label{tab:app_params_hparams}
  \vskip 0.1in
  \begin{center}
  \begin{footnotesize}
  \begin{minipage}[t]{0.425\textwidth}
    \centering
    \setlength{\tabcolsep}{2pt}
    \begin{tabular*}{\linewidth}{@{\extracolsep{\fill}}lrc}
      \toprule
      Module & Params & Inference \\
      \midrule
      Image encoder (ResNet-34)        & 21.28M & Active \\
      4-frame LiDAR \& BEV fusion      & 30.68M & Active \\
      2-layer cross-attn.\ planner     &  3.20M & Active \\
      Camera-free LiDAR static branch  &  0.70M & Active \\
      Aux.\ multi-step occupancy head  &  0.78M & Dropped \\
      \midrule
      Total (training)                 & 56.63M & -- \\
      Active (inference)               & \textbf{55.86M} & -- \\
      \bottomrule
    \end{tabular*}
  \end{minipage}
  \hfill
  \begin{minipage}[t]{0.555\textwidth}
    \centering
    \setlength{\tabcolsep}{2pt}
    \begin{tabular*}{\linewidth}{@{\extracolsep{\fill}}ll}
      \toprule
      Setting & Value \\
      \midrule
      Training data      & Full navtrain (103{,}288 scenes, 4f LiDAR) \\
      Schedule           & 30 epochs, batch size 96, cosine to $10^{-6}$ \\
      Optimizer / LR     & AdamW (decay $10^{-4}$), img $1.5{\times}10^{-4}$, rest $3.0{\times}10^{-4}$ \\
      Warmup / Clip      & 1.5 epochs linear warmup / grad norm 5.0 \\
      Camera dropout     & 50\% clean, 20\% feat.\ $U(0,0.2)$, 30\% color/patch \\
      $\mathcal{L}_{\text{occ}}$ weights & $1.0$ fut, $0.6$ all, $1.0$ stat ($t{=}0$), $0.5$ off-road \\
      $\mathcal{L}_{\text{hn}}$ setup    & Top-32 unsafe vs.\ safe; combined from ep.\ 6 \\
      \bottomrule
    \end{tabular*}
  \end{minipage}
  \end{footnotesize}
  \end{center}
  \vskip -0.1in
\end{table}

\emph{Hard-negative loss weights and derivation of \cref{rem:decoupled_barrier}.} In \cref{eq:hn_loss}, the re-weighted BCE term is $\mathcal{L}^{\text{bce}}_c = \frac{1}{K}\sum_{i=1}^K \omega_{c,i}\,\mathrm{BCE}(p_{c,i}, y_{c,i})$, where $\omega_{c,i}{=}\lambda_c$ for $i \in \mathcal{N}_c$ and $\omega_{c,i}{=}1$ otherwise. We use top-$16$ safe vs.\ top-$32$ unsafe candidates for $c \in \{\text{NC}, \text{DAC}, \text{TTC}\}$ (and top-$8$ all-safe vs.\ top-$32$ unsafe for $\mathcal{L}^{\text{m}}_{\text{score}}$), with criterion weights $(\beta_{\text{NC}}, \beta_{\text{DAC}}, \beta_{\text{TTC}}) = (1.0, 0.6, 0.5)$, margins $(m_{\text{NC}}, m_{\text{DAC}}, m_{\text{TTC}}, m_{\text{score}}) = (0.30, 0.30, 0.25, 0.35)$, and hard-negative BCE weights $\lambda_c \in \{5.0, 4.5, 4.0\}$.

\begin{proof}[Derivation of \cref{rem:decoupled_barrier}]
(1) The static branch maps $\mathbf{L}_{4\text{f}} \mapsto \mathbf{M}_{\text{stat}}$ with no parameter sharing and no path from $\mathbf{I}$; hence $\partial \mathbf{M}_{\text{stat}} / \partial \mathbf{I} \equiv \mathbf{0}$, and by \cref{eq:risk_extraction}, $(R_{\text{stat}}(\hat{\tau}), R_{\text{ttc}}(\hat{\tau}))$ is independent of $\mathbf{I}$ for any fixed $\hat{\tau}$.
(2) Let $D_i = 5 s_{\text{EP},i} + 5 p_{\text{TTC},i} + 2 s_{\text{Comf},i} > 0$. Substituting \cref{eq:static_penalty} into \cref{eq:final_score} yields
\begin{equation}
  S_i - S_i^{\text{base}} = w_2 \log(1 - \alpha_{\text{stat}} R_{\text{stat},i}) + w_4 \log\!\left(1 - \frac{5\alpha_{\text{ttc}} p_{\text{TTC},i} R_{\text{ttc},i}}{D_i}\right).
  \label{eq:app_proof_diff}
\end{equation}
Since $\alpha_{\text{stat}} R_{\text{stat},i}, \alpha_{\text{ttc}} R_{\text{ttc},i} \in [0, 1)$ and $5 p_{\text{TTC},i} \le D_i$, both logarithmic terms are non-positive, giving $S_i \le S_i^{\text{base}}$ with equality when $R_{\text{stat},i}{=}R_{\text{ttc},i}{=}0$.
(3) Applying \cref{eq:app_proof_diff} to an unobstructed candidate $s$ ($S_s = S_s^{\text{base}}$) and a blocked candidate $u$ (dropping the non-positive second term) gives $S_s - S_u \ge (S_s^{\text{base}} - S_u^{\text{base}}) - w_2 \log(1 - \alpha_{\text{stat}} R_{\text{stat},u})$. Thus $S_s > S_u$ whenever $S_u^{\text{base}} - S_s^{\text{base}} < w_2 \log\!\big((1 - \alpha_{\text{stat}} R_{\text{stat},u})^{-1}\big)$.
\end{proof}

\subsection{Exact Single-Trajectory Scoring}
\label{app:exact_scorer}

On final single-trajectory evaluation ($K{=}1$), our evaluation pipeline is bit-equivalent (0.000 maximum absolute error) to standalone official NAVSIM pdm\_score, so ClearDrive's 89.68 navtest PDMS is identical under the official single-trajectory evaluator. The 0.5--0.7 point gaps between literature tables and our unified re-evaluation of official public checkpoints (87.80 for WoTE's official epoch-29 checkpoint vs.\ 88.3 reported, 87.45 for DiffusionDrive vs.\ 88.1, and 90.47 for DiffusionDriveV2 vs.\ 91.2) reflect the released public checkpoints evaluated under one deterministic FP32 (TF32-off) environment, which is why \cref{tab:main_comparison} reports published and unified numbers separately.

In addition, when scoring $K > 1$ candidate trajectories together in one batch (needed for 512{,}000-trajectory calibration and multi-candidate diagnostics), NAVSIM v1.1's default batched script (pdm\_scorer.py) introduces two cross-proposal coupling bugs relative to calling standalone pdm\_score independently on each candidate. First, the driving-direction compliance (DDC) routine (lines 422--428) sums oncoming-traffic progress across the proposal axis instead of per-proposal pairs $[\text{ref}, \text{cand}_i]$. Second, score aggregation (line 178) normalizes ego progress by the batch-wide maximum across all $K$ candidates instead of the pairwise $\max(\text{ref}, \text{cand}_i)$. As a minimal reproduction on the first navtest scene (token 0000548db87959c2, $K{=}256$ refined WoTE candidates), the default batched scorer miscomputes DDC on 167 of 256 candidates and distorts EP on 136 of 256, with a maximum total-score error of 0.6135 (for example, candidate $k{=}48$ is scored 0.3865 with DDC 0.5000 and EP 0.4553, whereas standalone official pdm\_score gives 1.0000 with DDC 1.0000 and EP 1.0000). Fixing both lines yields our single-trajectory-equivalent batched scorer, verified to achieve exact 0.000 error across all 256 candidates. For ClearDrive training, our per-metric BCE heads supervise on the official precomputed 256-anchor NAVSIM sub-scores (where NC, DAC, TTC, and comfort are unaffected by lines 178 and 424), while we explicitly repair the line-178 EP normalization and recompute clean aggregate PDMS targets before training our hard-negative ranking loss $\mathcal{L}_{\text{hn}}$. Removing $\mathcal{L}_{\text{hn}}$ altogether (variant A4 in \cref{tab:ablation}) still achieves 89.55 PDMS on navtest, confirming that our gains do not stem from target cleanup alone.

\subsection{Three-Seed Reproducibility}
\label{app:seeds}

To verify training stability across random initializations, \cref{tab:app_seeds} compares three independent full-scale runs of ClearDrive trained without driving pretraining for 30 epochs on all 103{,}288 navtrain scenes (Seeds 2025, 2026, and 2027). Standard navtest PDMS is highly consistent across seeds (89.66$\pm$0.02, with 119.0$\pm$5.4 collisions and as few as 112 crashes on Seed 2027), 118-log dimmed brake-light performance stays high (82.32$\pm$0.77, with exact zero visual sensitivity in the pure-LiDAR branch across all three runs), and 512{,}000-trajectory calibration remains strong (AUROC 0.9535$\pm$0.0018, False-Safe 9.86$\pm$0.53\%). Across all three seeds, camera blackout averages 85.68$\pm$2.52 and rain-snow averages 82.68$\pm$1.24; even the lowest seed (82.16 and 80.99) still outperforms every baseline in \cref{tab:adverse_stress} by 3.5 to 30.8 points under camera blackout and 5.5 to 24.9 points under rain-snow degradation. For traceability of \cref{sec:ablation}, disabling the inference-time static penalty on A2 (w/o Camera Dropout) drops 118-log dimmed brake-light PDMS from 77.76 to 65.41 ($-$12.35, 440 crashes, 50.9\% affected logs), and on A4 (w/o Hard-Negative Loss) yields 73.14 to 69.80 ($-$3.34, 328 crashes).

\begin{table}[htbp]
  \caption{Three-seed reproducibility of ClearDrive (55.9M, 16.95\,ms) trained without driving pretraining for 30 epochs on all 103{,}288 navtrain scenes.}
  \label{tab:app_seeds}
  \vskip 0.1in
  \begin{center}
  \begin{footnotesize}
  \setlength{\tabcolsep}{2pt}
  \begin{tabular*}{\textwidth}{@{\extracolsep{\fill}}lcccccccc}
    \toprule
    Seed & navtest $\uparrow$ & NC $\uparrow$ & DAC $\uparrow$ & TTC $\uparrow$ & EP $\uparrow$ & Crashes $\downarrow$ & Queue-BL $\uparrow$ & Blackout / Rain-Snow $\uparrow$ \\
    \midrule
    Seed 2025 & 89.68 & 99.07 & 97.46 & 95.86 & 83.15 & 120 & 82.43 & 87.96 / 83.91 \\
    Seed 2026 & 89.68 & 99.02 & 97.46 & 96.39 & 82.60 & 125 & 83.21 & 82.16 / 80.99 \\
    Seed 2027 & 89.63 & 99.14 & 97.33 & 96.16 & 82.92 & 112 & 81.33 & 86.91 / 83.15 \\
    \midrule
    Mean $\pm$ Std & 89.66$\pm$0.02 & 99.08$\pm$0.05 & 97.42$\pm$0.06 & 96.14$\pm$0.22 & 82.89$\pm$0.23 & 119.0$\pm$5.4 & 82.32$\pm$0.77 & 85.68$\pm$2.52 / 82.68$\pm$1.24 \\
    \bottomrule
  \end{tabular*}
  \end{footnotesize}
  \end{center}
  \vskip -0.1in
\end{table}

\section{Hyperparameter Sensitivity}
\label{app:hyperparam}

ClearDrive's inference-time static penalty (\cref{eq:static_penalty}) uses three default physical constants fixed prior to evaluation, $p_{\text{stat}}{=}0.40$, $\alpha_{\text{stat}}{=}0.90$, and $\alpha_{\text{ttc}}{=}0.60$, without grid tuning on test logs. As a post-hoc flatness check, \cref{tab:app_hyperparam_grid} sweeps a $4 \times 4$ grid over $p_{\text{stat}} \in \{0.30, 0.40, 0.50, 0.60\}$ and $\alpha_{\text{stat}} \in \{0.50, 0.70, 0.90, 1.00\}$ (with $\alpha_{\text{ttc}}{=}0.60$) on both full navtest (12{,}146 frames) and 118-log dimmed brake lights (2{,}571 frames). Across all 16 combinations, navtest PDMS varies by only 0.04 points (89.64 to 89.68, with 120 to 123 collisions), and every setting with $\alpha_{\text{stat}} \ge 0.70$ keeps 118-log dimmed brake-light PDMS between 81.01 and 82.80 with near-zero drop relative to clean images (notably, the highest 118-log cell at 82.80 is not our default). \cref{tab:app_alpha_ttc} further scans $\alpha_{\text{ttc}} \in \{0.00, 0.30, 0.60, 0.90\}$. Adding the conservative TTC term ($\alpha_{\text{ttc}}{=}0.60$) lifts 118-log brake-light TTC from 78.69 to 92.69 while lowering navtest collisions from 127 to 120. These post-hoc sweeps confirm that the default choice $(0.40, 0.90, 0.60)$ lies inside a broad, flat plateau.

\begin{table}[htbp]
  \caption{Hyperparameter sensitivity across a $4 \times 4$ grid of $(p_{\text{stat}}, \alpha_{\text{stat}})$ with $\alpha_{\text{ttc}}{=}0.60$. Each cell stacks \emph{navtest PDMS [crashes]} (top) over \emph{118-log Queue-BL PDMS ($\Delta$) [crashes]} (bottom). The default setting $(0.40, 0.90)$ is marked with $^\star$.}
  \label{tab:app_hyperparam_grid}
  \vskip 0.1in
  \begin{center}
  \begin{footnotesize}
  \setlength{\tabcolsep}{2pt}
  \begin{tabular*}{\textwidth}{@{\extracolsep{\fill}}ccccc}
    \toprule
    $p_{\text{stat}}$ $\backslash$ $\alpha_{\text{stat}}$ & 0.50 & 0.70 & 0.90 & 1.00 \\
    \midrule
    \multirow{2}{*}{0.30} & 89.67 [123] & 89.67 [123] & 89.66 [\textbf{120}] & 89.64 [122] \\
                          & 79.58 ($-$0.68) [185] & 81.01 ($+$0.06) [147] & 82.42 ($+$0.44) [106] & 82.72 ($+$0.47) [\textbf{96}] \\
    \midrule
    \multirow{2}{*}{0.40} & 89.67 [123] & 89.67 [123] & \textbf{89.68} [\textbf{120}]$^\star$ & 89.65 [122] \\
                          & 79.63 ($-$0.78) [184] & 81.02 ($+$0.03) [147] & 82.43 ($+$0.41) [106] & 82.74 ($+$0.43) [\textbf{96}] \\
    \midrule
    \multirow{2}{*}{0.50} & \textbf{89.68} [123] & 89.67 [123] & \textbf{89.68} [\textbf{120}] & 89.65 [122] \\
                          & 79.69 ($-$0.75) [184] & 81.07 ($+$0.04) [148] & 82.47 ($+$0.40) [107] & 82.78 ($+$0.40) [97] \\
    \midrule
    \multirow{2}{*}{0.60} & \textbf{89.68} [123] & \textbf{89.68} [123] & \textbf{89.68} [\textbf{120}] & 89.64 [123] \\
                          & 79.75 ($-$0.78) [184] & 81.13 ($-$0.10) [147] & 82.55 ($+$0.39) [105] & \textbf{82.80} ($+$0.31) [97] \\
    \bottomrule
  \end{tabular*}
  \end{footnotesize}
  \end{center}
  \vskip -0.1in
\end{table}

\begin{table}[htbp]
  \caption{Sensitivity to the TTC penalty strength $\alpha_{\text{ttc}}$ with $p_{\text{stat}}{=}0.40$ and $\alpha_{\text{stat}}{=}0.90$.}
  \label{tab:app_alpha_ttc}
  \vskip 0.1in
  \begin{center}
  \begin{footnotesize}
  \setlength{\tabcolsep}{2pt}
  \begin{tabular*}{\textwidth}{@{\extracolsep{\fill}}lccccccc}
    \toprule
    $\alpha_{\text{ttc}}$ & navtest $\uparrow$ & Crashes $\downarrow$ & TTC $\uparrow$ & 118-Log Clean & BL Dim ($\Delta$) $\uparrow$ & BL Crashes $\downarrow$ & BL TTC $\uparrow$ \\
    \midrule
    0.00 & 89.61 & 127 & 95.66 & 79.04 & 78.45 ($-$0.59) & 152 & 78.69 \\
    0.30 & 89.67 & 123 & 95.80 & 79.76 & 79.26 ($-$0.50) & 137 & 82.03 \\
    0.60 (default) & \textbf{89.68} & \textbf{120} & 95.86 & 82.02 & 82.43 ($+$0.41) & 106 & 92.69 \\
    0.90 & 89.63 & 125 & \textbf{95.87} & \textbf{82.18} & \textbf{82.79} ($+$0.61) & \textbf{97} & \textbf{94.32} \\
    \bottomrule
  \end{tabular*}
  \end{footnotesize}
  \end{center}
  \vskip -0.1in
\end{table}

\section{Extended Brake-Light Analysis}
\label{app:brakelight}

\subsection{Automated Masking Protocol}
\label{app:brakelight_mask}

All 118-log traffic-queue frames ($N{=}2{,}571$) and the 5-log Shard-0 test subset ($N{=}501$) are extracted fully automatically using causal current-frame ($t{=}0$) criteria without manual box annotation or future-motion filtering. For every stationary frame ($v_0 < 0.2$\,m/s), we select forward vehicles with 3D bounding boxes in $x \in [2, 35]$\,m and $|y| < 4.5$\,m and project each box onto the raw front camera image ($1080 \times 1920$, 4-pixel padding). Lit brake-light pixels are segmented automatically using the RGB redness rule $R > 0.45$ and $R - \max(G, B) > 0.15$ inside the projected box (requiring at least 20 red pixels), while excluding red-painted vehicles where red pixels exceed 25\% of the projected box area. Under \emph{Dimmed Brake Lights}, masked pixels are replaced by dark gray ($0.45\times$ BT.601 luminance) with a 1-pixel Gaussian feather ($5 \times 5$, $\sigma{=}1.0$); under \emph{Inpainting}, the mask is dilated by 2 pixels and filled via Telea inpainting (yielding dimmed PDMS of 30.12 for TransFuser, 32.27 for DiffusionDrive, 25.04 for DiffusionDriveV2, 60.00 for GTRS-Dense, and 33.80 for WoTE across all 118 logs); under \emph{Same-Area Body Dimming}, the exact same pixel count is selected from non-red pixels of the projected lead box nearest to the brake-light centroid. Under the same raw front-camera denominator ($1080 \times 1920$), mean brake-light area is 0.2367\% (0.24\%) across all 118 logs and 0.1032\% (0.10\%) across the 5 Shard-0 logs (reflecting slightly larger lead distances in Shard-0); relative to the stitched three-view input ($1024 \times 4096$) and resized network input ($256 \times 1024$), the 118-log mean modified area is 0.1169\% and 0.1699\% respectively.

\subsection{Six-Model Bidirectional Tests}
\label{app:brakelight_six}

To verify whether brake-light reliance extends to additional paradigms beyond our main ResNet-34 camera-LiDAR table, including a larger-backbone multi-target distiller (Hydra-MDP, V2-99) and camera-only 4-frame video world models (WorldDrive Stage-1 and Stage-2), we run bidirectional tests on the 5-log Shard-0 traffic-queue subset ($N{=}501$ non-red lead-vehicle frames, mean brake-light area 0.10\% of the front image). Alongside dimming only the lead brake lights (\emph{BL Dim}) and darkening an equal pixel area on the car body (\emph{Body Area}), we test removing all exterior red pixels such as traffic lights and signs (\emph{Ext.\ Red}, covering 0.59\% of the image, nearly six times larger than brake lights) and a reverse dusk test (\emph{Dusk+BL}) where the entire frame is darkened to dusk lighting except for keeping the 0.10\% lead brake-light pixels bright.

As shown in \cref{tab:app_shard0_6models}, dimming only the lead brake lights causes severe PDMS drops across all six models ($-$13.22 to $-$33.53 points), including camera-only 4-frame WorldDrive-S1 ($-$27.64) and WorldDrive-S2 ($-$13.22), confirming that multi-frame visual history alone does not prevent brake-light dominance, whereas dimming an equal body region or removing exterior red traffic lights has a much smaller effect. Conversely, preserving only the 0.10\% lead brake lights under dusk lighting (\emph{Dusk+BL} vs.\ \emph{Dusk}) immediately recovers $+$17.14 to $+$41.22 PDMS across all six models (for example, restoring WoTE from 43.12 to 75.87). Both dimming and preservation tests therefore confirm that lead brake lights act as a dominant visual trigger across existing architectures.

\begin{table}[htbp]
  \caption{Bidirectional brake-light tests on the 5-log Shard-0 traffic-queue subset ($N{=}501$, mean brake-light area 0.10\% of frame, LiDAR untouched for multimodal models). Hydra-MDP uses its official V2-99 checkpoint and WorldDrive is a camera-only 4-frame video world model (included here for cross-paradigm breadth outside our ResNet-34 main table). BL Dim dims only lead brake lights; Body Area darkens an equal area on the lead car body; Ext.\ Red dims exterior red regions (0.59\% of frame); Dusk+BL applies dusk darkening while keeping only the 0.10\% lead brake lights bright (gain reported relative to Dusk).}
  \label{tab:app_shard0_6models}
  \vskip 0.1in
  \begin{center}
  \begin{footnotesize}
  \setlength{\tabcolsep}{2pt}
  \begin{tabular*}{\textwidth}{@{\extracolsep{\fill}}lcccccc}
    \toprule
    Method & Clean & BL Dim ($\Delta$) & Body Area ($\Delta$) & Ext.\ Red ($\Delta$) & Dusk & Dusk+BL (Gain) \\
    \midrule
    TransFuser               & 66.44 & 38.90 ($-$27.54) & 66.67 ($+$0.23) & 63.15 ($-$3.29)  & 55.85 & 72.99 ($+$17.14) \\
    DiffusionDrive           & 76.92 & 50.42 ($-$26.50) & 77.75 ($+$0.83) & 76.07 ($-$0.85)  & 56.64 & 78.05 ($+$21.41) \\
    WoTE                     & 74.88 & 43.23 ($-$31.65) & 77.62 ($+$2.74) & 73.29 ($-$1.59)  & 43.12 & 75.87 ($+$32.75) \\
    Hydra-MDP (V2-99)        & 98.87 & 65.34 ($-$33.53) & 98.87 ($+$0.00) & 86.81 ($-$12.06) & 43.59 & 84.81 ($+$41.22) \\
    WorldDrive-S1 (Cam, 4f)  & 76.18 & 48.54 ($-$27.64) & 75.52 ($-$0.66) & 76.36 ($+$0.18)  & 51.99 & 80.42 ($+$28.43) \\
    WorldDrive-S2 (Cam, 4f)  & 51.60 & 38.37 ($-$13.22) & 50.03 ($-$1.57) & 52.88 ($+$1.28)  & 39.00 & 63.92 ($+$24.92) \\
    \bottomrule
  \end{tabular*}
  \end{footnotesize}
  \end{center}
  \vskip -0.1in
\end{table}

\subsection{Log-Level Macro Averages}
\label{app:brakelight_macro}

To confirm that the 118-log results in \cref{tab:brakelight_118} are not skewed by a few long traffic queues, \cref{tab:app_log118_macro} reports equal-weight log-level macro averages across all 118 independent test logs. Every baseline exhibits a large log-level drop under dimmed brake lights ($-$5.43 to $-$24.19 PDMS) and grayscale ($-$10.06 to $-$28.38 PDMS), whereas ClearDrive maintains 83.17 log-macro PDMS under dimmed brake lights ($+$0.34) and 82.81 under full grayscale ($-$0.02). Across all 2{,}571 frames in the 118 logs, ClearDrive's pure-LiDAR static branch shows exact zero output change across dimmed, inpainted, and grayscale images, while achieving 79.09\% IoU (85.48\% recall, 91.36\% precision) on stationary obstacles. Accounting for within-log frame correlation via 1{,}000-resample log-cluster bootstrapping over all 118 logs confirms tight 95\% confidence intervals for dimmed brake-light $\Delta$PDMS, spanning [$-$41.59, $-$31.66] for WoTE, [$-$16.57, $-$10.59] for DiffusionDriveV2, [$-$20.01, $-$11.46] and [$-$9.68, $-$5.01] for their static-branch plug-ins, [$-$2.51, $-$0.76] for ClearDrive Base Only, and [$-$0.20, $+$1.09] for ClearDrive.

\begin{table}[htbp]
  \caption{Equal-weight log-level macro PDMS across all 118 unseen NAVSIM test logs ($N{=}2{,}571$). Every log receives equal weight regardless of queue duration.}
  \label{tab:app_log118_macro}
  \vskip 0.1in
  \begin{center}
  \begin{footnotesize}
  \setlength{\tabcolsep}{2pt}
  \begin{tabular*}{\textwidth}{@{\extracolsep{\fill}}lcccc}
    \toprule
    Method & Clean & BL Dim ($\Delta$) & Same-Area Body ($\Delta$) & Grayscale ($\Delta$) \\
    \midrule
    TransFuser              & 64.66 & 44.57 ($-$20.09) & 64.36 ($-$0.30) & 39.57 ($-$25.09) \\
    DiffusionDrive          & 65.75 & 48.81 ($-$16.94) & 64.95 ($-$0.80) & 50.20 ($-$15.55) \\
    DiffusionDriveV2        & 50.60 & 40.38 ($-$10.22) & 49.02 ($-$1.58) & 40.54 ($-$10.06) \\
    GTRS-Dense              & 71.14 & 65.71 ($-$5.43)  & 71.07 ($-$0.07) & 44.67 ($-$26.47) \\
    WoTE                    & 72.76 & 48.57 ($-$24.19) & 72.55 ($-$0.21) & 44.38 ($-$28.38) \\
    \midrule
    ClearDrive (Base Only)  & 75.49 & 74.48 ($-$1.01)  & 75.55 ($+$0.06) & 74.72 ($-$0.77) \\
    ClearDrive (Ours)       & \textbf{82.83} & \textbf{83.17} ($+$0.34) & \textbf{82.85} ($+$0.02) & \textbf{82.81} ($-$0.02) \\
    \bottomrule
  \end{tabular*}
  \end{footnotesize}
  \end{center}
  \vskip -0.1in
\end{table}

\subsection{Static Persistence Diagnostic}
\label{app:brakelight_horizon}

\begin{figure}[t]
  \centering
  \includegraphics[width=0.98\textwidth]{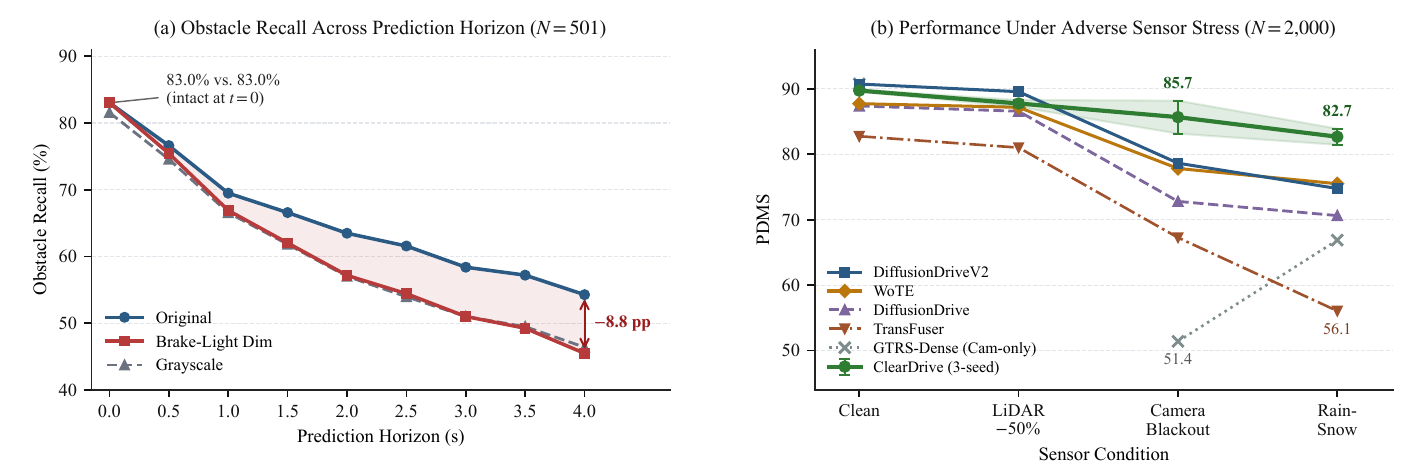}
  \caption{Supplementary diagnostic and robustness trends. (a) Obstacle recall decoded from frozen WoTE shared BEV features on Shard-0 ($N{=}501$): current-frame recall is unchanged at $t{=}0$ (83.0\% vs.\ 83.0\%), then diverges monotonically to $-$8.8 percentage points at $t{=}4.0$\,s under dimmed brake lights, closely tracking full grayscale. (b) PDMS across adverse sensor conditions on 2{,}000 navtest scenes across all six evaluated models (three-seed mean $\pm$ std for ClearDrive, matching \cref{tab:adverse_stress}): ClearDrive maintains stable performance across LiDAR dropout, camera blackout, and rain-snow degradation while baselines drop sharply (camera-only GTRS-Dense is evaluated on clean, camera blackout, and rain-snow conditions).}
  \label{fig:app_trends}
\end{figure}

In \cref{sec:analysis}, we observed that missing brake lights cause future obstacle recall decoded from frozen WoTE shared BEV features to decay toward the end of the 4.0\,s horizon (\cref{fig:app_trends}a). Because every NAVSIM trajectory spans 4.0\,s, ClearDrive physically checks stationary obstacles across all 4.0\,s waypoints in \cref{sec:static_penalty}. As a post-hoc diagnostic illustrating why shorter horizons fail, \cref{tab:app_hold_horizon} tests enforcing $t{=}0$ stationary obstacle persistence over 0\,s, 2.0\,s, 3.0\,s, and 4.0\,s on the same occupancy-augmented WoTE probe variant from \cref{sec:horizon_effect} ($N{=}501$; its unpenalized baseline scores 80.00 clean and 44.33 dimmed, differing from vanilla WoTE's 74.88 and 43.23 in \cref{tab:app_shard0_6models} due to the added occupancy head). On Shard-0, enforcing persistence only up to 2.0\,s or 3.0\,s selects the exact same top-1 trajectories as the fused map alone (67.03 PDMS, 94 collisions), even though the two horizons differ on full 12{,}146-frame navtest (88.00 with 162 crashes at 2.0\,s vs.\ 87.99 with 164 crashes at 3.0\,s). This occurs because the fused occupancy map still retains high recall through 3.0\,s while trajectories starting from rest reach a lead car 8--10\,m ahead primarily during the final 3.0--4.0\,s window where dimmed recall drops. Holding stationary obstacles over the full 4.0\,s trajectory horizon raises dimmed brake-light PDMS from 44.33 to 85.49 and cuts collisions from 250 to 12.

\begin{table}[htbp]
  \caption{Post-hoc static persistence horizon diagnostic on Shard-0 ($N{=}501$) using the occupancy-augmented WoTE probe variant from \cref{sec:horizon_effect} (unpenalized baseline 80.00 clean / 44.33 dimmed, vs.\ vanilla WoTE 74.88 / 43.23 in \cref{tab:app_shard0_6models}). Rows for 0.0\,s, 2.0\,s, and 3.0\,s match identically on Shard-0 because stopped-queue trajectories only contact a lead car 8--10\,m ahead during 3.0--4.0\,s (while differing on full 12{,}146 navtest).}
  \label{tab:app_hold_horizon}
  \vskip 0.1in
  \begin{center}
  \begin{footnotesize}
  \setlength{\tabcolsep}{2pt}
  \begin{tabular*}{\textwidth}{@{\extracolsep{\fill}}lcccccc}
    \toprule
    Persistence Horizon & Clean PDMS & Clean Crashes & BL Dim PDMS $\uparrow$ & BL NC $\uparrow$ & BL TTC $\uparrow$ & BL Crashes $\downarrow$ \\
    \midrule
    Baseline (no persistence) & 80.00 & 15 & 44.33 & 50.10 & 36.73 & 250 \\
    0.0\,s (fused map only)   & 84.31 & \textbf{12} & 67.03 & 81.24 & 47.90 & 94 \\
    2.0\,s stationary hold    & 84.31 & \textbf{12} & 67.03 & 81.24 & 47.90 & 94 \\
    3.0\,s stationary hold    & 84.31 & \textbf{12} & 67.03 & 81.24 & 47.90 & 94 \\
    4.0\,s full horizon hold  & \textbf{84.60} & 13 & \textbf{85.49} & \textbf{97.60} & \textbf{70.66} & \textbf{12} \\
    \bottomrule
  \end{tabular*}
  \end{footnotesize}
  \end{center}
  \vskip -0.1in
\end{table}

\subsection{Natural Unlit Lead-Vehicle Queues}
\label{app:brakelight_unlit}

To verify that brake-light failures occur on completely unmodified real sensor data rather than edited images alone, we scan all 136 unfiltered NAVSIM test logs (69{,}405 valid frames) using strictly causal current-frame ($t \le 0$) filters to extract every stationary ego frame ($v_0 < 0.2$\,m/s) stopped behind a same-lane stationary non-red lead vehicle ($x \in [2, 35]$\,m, $|y| < 2.2$\,m, $|v_{\text{past}}| < 0.2$\,m/s, projected area $\ge 400$\,px) whose front-camera projection naturally contains fewer than 20 red brake-light pixels (such as vehicles stopped with handbrakes, dim truck tail lamps, or shaded drop-off zones). This scan yields $N{=}422$ completely unmodified frames across 32 unseen test logs (380 persistent-stop frames with $\text{lead disp}_{4\text{s}} \le 1.0$\,m and 39 lead-departure frames with $> 2.0$\,m), evaluated without subsampling. As shown in \cref{tab:app_unlit_natural}, existing baselines still suffer 8.8\% to 19.4\% crash rates on these unedited scenes (82 crashes for WoTE, 63 for DiffusionDriveV2, 47 for GTRS-Dense), whereas ClearDrive achieves the highest overall PDMS (68.55, 95\% log-cluster bootstrap CI [57.02, 83.22]), highest NC (96.45) and TTC (95.02), and lowest crash rate (3.79\%, 95\% CI [1.15\%, 7.01\%], 16 crashes, cutting crashes by 80.5\% vs.\ WoTE and 74.6\% vs.\ DiffusionDriveV2, whose crash-rate CI [7.26\%, 25.78\%] is strictly non-overlapping). Paired log-cluster bootstrap differences confirm statistically significant PDMS gains over WoTE ($+$11.58 [$+$0.70, $+$30.34]) and GTRS-Dense ($+$5.16 [$+$0.81, $+$12.37]), while PDMS CIs overlap with Base Only and DDv2+Static because both already incorporate our 4-frame training or static branch.

\begin{table}[htbp]
  \caption{Evaluation on 422 completely unmodified naturally unlit stationary lead-vehicle frames across 32 unseen NAVSIM test logs (zero pixel edits, 1{,}000-resample log-cluster bootstrap 95\% CIs). CD Gain reports ClearDrive's paired PDMS difference over each row [95\% CI]; Persist.\ denotes persistent stops ($n{=}380$) and Dep.\ denotes lead departures ($n{=}39$).}
  \label{tab:app_unlit_natural}
  \vskip 0.1in
  \begin{center}
  \begin{footnotesize}
  \setlength{\tabcolsep}{1.0pt}
  \begin{tabular*}{\textwidth}{@{\extracolsep{\fill}}lccccccc}
    \toprule
    Method & All PDMS [95\% CI] $\uparrow$ & CD Gain [95\% CI] & NC $\uparrow$ & TTC $\uparrow$ & Crashes (Rate) $\downarrow$ & Persist.\ (Cr.) & Dep.\ (Cr.) \\
    \midrule
    TransFuser             & 62.74 [47.01, 77.00] & $+$5.81 [$-$1.42, $+$18.79] & 89.81 & 70.14 & 43 (10.19\%) & 59.70 (39) & \textbf{97.16} (\textbf{1}) \\
    DiffusionDrive         & 66.84 [53.13, 82.60] & $+$1.71 [$-$4.97, $+$13.38] & 91.23 & 85.07 & 37 (8.77\%)  & 64.26 (33) & 97.13 (\textbf{1}) \\
    WoTE                   & 56.97 [37.73, 75.80] & $+$11.58 [$+$0.70, $+$30.34] & 80.81 & 70.38 & 82 (19.43\%) & 53.09 (80) & 94.66 (2) \\
    DiffusionDriveV2       & 65.04 [47.63, 79.26] & $+$3.51 [$-$3.29, $+$18.15] & 85.07 & 71.33 & 63 (14.93\%) & 62.60 (58) & 92.31 (3) \\
    GTRS-Dense (V2-99)     & 63.39 [51.55, 78.50] & $+$5.16 [$+$0.81, $+$12.37] & 88.86 & 86.49 & 47 (11.14\%) & 60.37 (44) & 91.08 (3) \\
    \midrule
    WoTE + Static Branch   & 62.00 [45.12, 80.80] & $+$6.55 [$-$3.27, $+$21.33] & 86.26 & 84.36 & 59 (13.98\%) & 58.40 (57) & 94.09 (2) \\
    DDv2 + Static Branch   & 68.13 [52.97, 83.17] & $+$0.42 [$-$6.45, $+$13.70] & 92.65 & 86.97 & 31 (7.35\%)  & 65.85 (28) & 87.91 (3) \\
    \midrule
    ClearDrive (Base Only) & 67.51 [55.72, 82.03] & $+$1.03 [$-$1.08, $+$5.25]  & 95.73 & 91.71 & 19 (4.50\%)  & 64.77 (18) & 95.00 (\textbf{1}) \\
    ClearDrive (Ours)      & \textbf{68.55} [57.02, 83.22] & --                 & \textbf{96.45} & \textbf{95.02} & \textbf{16} (\textbf{3.79\%}) & \textbf{66.22} (\textbf{15}) & 89.88 (\textbf{1}) \\
    \bottomrule
  \end{tabular*}
  \end{footnotesize}
  \end{center}
  \vskip -0.1in
\end{table}

\section{Additional Robustness Analyses}
\label{app:lowlight_stress}

\subsection{Natural Low-Light Logs}
\label{app:dark10}

To verify robustness without any synthetic image edits, we sort all 136 official navtest logs by mean front-camera luminance and compare performance on the darkest 10\% of logs (14 logs, 1{,}227 frames, mean luminance 81.6) against the remaining 90\% (122 logs, 10{,}919 frames, mean luminance 106.8), as well as on the 488 individual frames with luminance below 65. As reported in \cref{tab:app_dark10}, camera-only GTRS-Dense drops by 3.17 points on the darkest 10\% logs (90.57 to 87.40, 21 collisions), falling behind ClearDrive (88.15 PDMS, 13 collisions). Across all six evaluated models, ClearDrive achieves the highest NC (98.98) and the fewest collisions on the darkest 10\% logs (13 vs.\ 21--28), and records only 6 collisions on frames with luminance below 65.

\begin{table}[htbp]
  \caption{Evaluation on unmodified natural low-light slices of official navtest, covering the darkest 10\% of logs (14 logs, 1{,}227 frames), the remaining 90\% of logs (122 logs, 10{,}919 frames), and the darkest individual frames (mean front-camera luminance $< 65$, 488 frames across 31 logs). Cr.\ denotes collisions and Luma denotes mean front-camera luminance.}
  \label{tab:app_dark10}
  \vskip 0.1in
  \begin{center}
  \begin{footnotesize}
  \setlength{\tabcolsep}{2pt}
  \begin{tabular*}{\textwidth}{@{\extracolsep{\fill}}lccccccc}
    \toprule
    Method & Dark 10\% PDMS & Dark NC & Dark Cr.\ $\downarrow$ & Rest 90\% PDMS & $\Delta$ (Dark$-$Rest) & Luma $<65$ & Luma $<65$ Cr.\ $\downarrow$ \\
    \midrule
    TransFuser         & 79.66 & 97.84 & 27 & 83.12 & $-$3.46 & 79.20 & 19 \\
    DiffusionDrive     & 84.40 & 97.88 & 27 & 87.79 & $-$3.39 & 83.33 & 14 \\
    WoTE               & 85.62 & 97.84 & 28 & 88.05 & $-$2.43 & 83.52 & 10 \\
    DiffusionDriveV2   & \textbf{89.36} & 98.04 & 24 & \textbf{90.59} & \textbf{$-$1.23} & \textbf{88.73} & 11 \\
    GTRS-Dense (16k)   & 87.40 & 98.33 & 21 & 90.57 & $-$3.17 & 88.10 & \textbf{5} \\
    \midrule
    ClearDrive (Ours)  & 88.15 & \textbf{98.98} & \textbf{13} & 89.85 & $-$1.70 & 87.19 & 6 \\
    \bottomrule
  \end{tabular*}
  \end{footnotesize}
  \end{center}
  \vskip -0.1in
\end{table}

\subsection{Collision Breakdown}

\cref{tab:app_crash_venn} decomposes exact collision outcomes across all 12{,}146 navtest frames. Relative to WoTE (190 collisions), ClearDrive (120 collisions) eliminates 153 collisions (4 stationary and 149 moving; 78 in 0.1--3.5\,s and 75 in 3.6--4.0\,s) while sharing 37 collisions and introducing 83, yielding a net reduction of 70 collisions ($-$36.8\%). Comparing ClearDrive with and without the camera-free static penalty isolates its effect on clean driving, where the training-free static penalty resolves 11 additional collisions (1 stationary, 10 moving) while introducing only 1 new collision, an 11:1 fix-to-regression ratio.

\begin{table}[htbp]
  \caption{Pairwise collision decomposition across all 12{,}146 navtest scenes (136 logs). ClearDrive eliminates 153 of WoTE's 190 collisions, and its static penalty achieves an 11:1 fix-to-regression ratio over the base planner alone.}
  \label{tab:app_crash_venn}
  \vskip 0.1in
  \begin{center}
  \begin{footnotesize}
  \setlength{\tabcolsep}{2pt}
  \begin{tabular*}{\textwidth}{@{\extracolsep{\fill}}lccccc}
    \toprule
    Comparison ($A \to B$) & Crashes & Fixed ($A$ crash, $B$ safe) & Shared & New ($A$ safe, $B$ crash) & Net Change \\
    \midrule
    WoTE $\to$ ClearDrive (Base Only)  & 190 $\to$ 130 & 147 (3 stat, 144 mov) & 43  & 87 & $-$60 ($-$31.6\%) \\
    WoTE $\to$ ClearDrive (Full)       & 190 $\to$ 120 & 153 (4 stat, 149 mov) & 37  & 83 & $-$70 ($-$36.8\%) \\
    ClearDrive Base $\to$ Full         & 130 $\to$ 120 & 11 (1 stat, 10 mov)   & 119 & 1  & $-$10 (11:1 ratio) \\
    \bottomrule
  \end{tabular*}
  \end{footnotesize}
  \end{center}
  \vskip -0.1in
\end{table}

\subsection{Full Stress Sub-Metrics}

\cref{tab:app_stress_full} expands \cref{tab:adverse_stress} with complete NC, DAC, TTC, EP, PDMS, and collision counts across all four stress settings (including 30\% LiDAR dropout) on the 2{,}000-scene navtest evaluation slice, and \cref{fig:app_trends}b visualizes the degradation curves across conditions. Under camera blackout and simultaneous rain-snow degradation, ClearDrive leads on every safety sub-metric (NC, DAC, TTC, and collision count) as well as overall PDMS.

\begin{table}[htbp]
  \caption{Complete sub-metric breakdown for adverse-sensor stress tests on 2{,}000 navtest frames across all six evaluated models (ClearDrive reports Seed 2025; three-seed means appear in \cref{tab:adverse_stress} and Appendix~\ref{app:seeds}). GTRS-Dense is camera-only (N/A on LiDAR dropout).}
  \label{tab:app_stress_full}
  \vskip 0.06in
  \begin{center}
  \begin{footnotesize}
  \renewcommand{\arraystretch}{0.92}
  \setlength{\tabcolsep}{2pt}
  \begin{tabular*}{\textwidth}{@{\extracolsep{\fill}}llcccccc}
    \toprule
    Condition & Method & NC $\uparrow$ & DAC $\uparrow$ & TTC $\uparrow$ & EP $\uparrow$ & PDMS $\uparrow$ & Crashes $\downarrow$ \\
    \midrule
    \multirow{6}{*}{Camera Blackout}
      & TransFuser       & 90.33 & 84.60 & 81.45 & 62.65 & 67.27 & 207 \\
      & DiffusionDrive   & 89.35 & 90.85 & 79.25 & 70.52 & 72.80 & 217 \\
      & WoTE             & 97.62 & 93.25 & 91.85 & 65.17 & 77.83 & 50  \\
      & DiffusionDriveV2 & 94.35 & 94.25 & 86.40 & 72.34 & 78.64 & 115 \\
      & GTRS-Dense       & 81.95 & 78.00 & 71.25 & 43.61 & 51.40 & 376 \\
      & ClearDrive (Ours)& \textbf{98.32} & \textbf{97.25} & \textbf{94.30} & \textbf{81.18} & \textbf{87.96} & \textbf{34} \\
    \midrule
    \multirow{5}{*}{LiDAR $-$30\%}
      & TransFuser       & 97.55 & 91.75 & 93.15 & 76.47 & 82.35 & 52 \\
      & DiffusionDrive   & 98.12 & 96.15 & 94.90 & 80.50 & 87.24 & 38 \\
      & WoTE             & 98.52 & 96.35 & 95.95 & 79.91 & 87.63 & 31 \\
      & DiffusionDriveV2 & 98.40 & \textbf{97.20} & 94.65 & \textbf{85.93} & \textbf{90.03} & 32 \\
      & ClearDrive (Ours)& \textbf{98.72} & \textbf{97.20} & \textbf{96.10} & 82.64 & 89.42 & \textbf{28} \\
    \midrule
    \multirow{5}{*}{LiDAR $-$50\%}
      & TransFuser       & 97.45 & 90.40 & 92.95 & 75.26 & 81.02 & 54 \\
      & DiffusionDrive   & 98.02 & 95.50 & 94.55 & 79.93 & 86.58 & 40 \\
      & WoTE             & 98.58 & 96.00 & \textbf{95.90} & 79.47 & 87.18 & 30 \\
      & DiffusionDriveV2 & 98.50 & \textbf{96.95} & 94.00 & \textbf{85.62} & \textbf{89.57} & 31 \\
      & ClearDrive (Ours)& \textbf{98.92} & 96.20 & 95.00 & 82.01 & 88.22 & \textbf{22} \\
    \midrule
    \multirow{6}{*}{Rain-Snow}
      & TransFuser       & 85.90 & 76.20 & 75.00 & 52.12 & 56.05 & 305 \\
      & DiffusionDrive   & 89.45 & 88.05 & 79.55 & 68.44 & 70.63 & 214 \\
      & WoTE             & 96.20 & 91.30 & 89.70 & 64.69 & 75.50 & 79  \\
      & DiffusionDriveV2 & 93.88 & 91.20 & 85.85 & 67.37 & 74.77 & 126 \\
      & GTRS-Dense       & 88.05 & 86.80 & 78.55 & 62.26 & 66.88 & 251 \\
      & ClearDrive (Ours)& \textbf{97.62} & \textbf{94.75} & \textbf{91.75} & \textbf{78.16} & \textbf{83.91} & \textbf{50} \\
    \bottomrule
  \end{tabular*}
  \end{footnotesize}
  \end{center}
  \vskip -0.1in
\end{table}

To verify robustness beyond perturbations related to training augmentations, \cref{tab:app_unseen_corrupt} evaluates three unseen camera corruptions never applied during ClearDrive training (dense fog, motion blur, and intense sun glare) on the same 2{,}000 navtest scenes. Under intense sun glare, WoTE drops 3.53 points (87.74 to 84.21, 55 crashes), whereas ClearDrive maintains 89.27$\pm$0.18 across three seeds (only $-$0.47 from clean 89.74$\pm$0.16, with 25--30 crashes), confirming generalization to unseen visual corruptions.

\begin{table}[!htbp]
  \caption{Unseen camera corruptions never included in ClearDrive's training augmentations on 2{,}000 navtest frames (PDMS $\uparrow$, crashes in parentheses; three-seed mean $\pm$ std for ClearDrive).}
  \label{tab:app_unseen_corrupt}
  \vskip 0.06in
  \begin{center}
  \begin{footnotesize}
  \setlength{\tabcolsep}{2pt}
  \begin{tabular*}{\textwidth}{@{\extracolsep{\fill}}lcccc}
    \toprule
    Method & Clean & Dense Fog & Motion Blur & Sun Glare \\
    \midrule
    WoTE                             & 87.74 (29) & 86.50 (31) & 87.08 (33) & 84.21 (55) \\
    ClearDrive (Base Only, Seed 2025)& 89.90 (22) & 89.68 (27) & 88.70 (31) & \textbf{89.06} (\textbf{30}) \\
    ClearDrive (Ours, Seed 2025)     & \textbf{89.96} (\textbf{21}) & \textbf{89.70} (\textbf{26}) & \textbf{88.88} (\textbf{29}) & 89.05 (\textbf{30}) \\
    \midrule
    ClearDrive (3-Seed Mean $\pm$ Std) & 89.74$\pm$0.16 & 89.58$\pm$0.11 & 88.75$\pm$0.49 & 89.27$\pm$0.18 \\
    \bottomrule
  \end{tabular*}
  \end{footnotesize}
  \end{center}
  \vskip -0.1in
\end{table}

\subsection{Unfiltered Natural Driving Distribution}
\label{app:unfiltered}

\cref{tab:app_census} quantifies the stationary distribution gap between filtered NAVSIM splits and unfiltered real driving logs. Filtered navtrain (103{,}288 scenes) and navtest (12{,}146 scenes) retain only 14 (0.014\%) and 3 (0.025\%) persistent-stop frames ($v_0 < 0.2$\,m/s and 4\,s human travel $\le 1.0$\,m), whereas unfiltered test logs contain 34.05\% stationary frames and 30.31\% persistent stops (over 2{,}200$\times$ higher). Sampling all 136 unfiltered test logs uniformly at $\text{stride}{=}10$ ($N{=}7{,}010$) preserves these exact shares within 0.08 percentage points.

As shown in \cref{tab:app_unfiltered_136}, evaluating unmodified sensors on this natural city driving distribution reverses the filtered navtest ranking. DiffusionDriveV2 drops from 90.47 on navtest to 75.64 (last place, 1{,}002 crashes, 51.83 on persistent stops), reflecting its aggressive RL policy trained on only 14 persistent-stop frames. ClearDrive ranks first overall at 85.54 PDMS (85.55$\pm$0.16 across three seeds), leading GTRS-Dense by $+$2.81 (which attains fewer crashes at the cost of much lower EP, 67.54 vs.\ 77.63), WoTE by $+$3.47, and DiffusionDriveV2 by $+$9.90.

\begin{table}[htbp]
  \caption{Stationary and persistent-stop frame census comparing filtered navtrain and navtest splits against all 136 unfiltered NAVSIM test logs.}
  \label{tab:app_census}
  \vskip 0.1in
  \begin{center}
  \begin{footnotesize}
  \setlength{\tabcolsep}{2pt}
  \begin{tabular*}{\textwidth}{@{\extracolsep{\fill}}lccccc}
    \toprule
    Dataset Split & Logs & Valid Frames & Stationary ($v_0 < 0.2$\,m/s) & Persistent Stop ($\text{disp}_{4\text{s}} \le 1$\,m) & Persist.\ / Stat. \\
    \midrule
    navtrain (filtered)           & 1{,}192 & 103{,}288 & 5{,}870 (5.68\%)   & 14 (0.014\%)      & 0.24\% \\
    navtest (filtered)            & 136     & 12{,}146  & 584 (4.81\%)       & 3 (0.025\%)       & 0.51\% \\
    Unfiltered 136 logs (full)    & 136     & 69{,}405  & 23{,}630 (34.05\%) & 21{,}035 (30.31\%)& 89.02\% \\
    Unfiltered 136 logs (stride 10)& 136    & 7{,}010   & 2{,}388 (34.07\%)  & 2{,}130 (30.39\%) & 89.20\% \\
    \bottomrule
  \end{tabular*}
  \end{footnotesize}
  \end{center}
  \vskip -0.1in
\end{table}

\begin{table}[htbp]
  \caption{Evaluation on all 136 unfiltered NAVSIM test logs ($N{=}7{,}010$, stride 10, unmodified sensors; 2{,}388 stationary, 4{,}622 moving, 2{,}130 persistent-stop frames). Best single-model values in bold; bottom row reports ClearDrive three-seed mean $\pm$ std.}
  \label{tab:app_unfiltered_136}
  \vskip 0.1in
  \begin{center}
  \begin{footnotesize}
  \setlength{\tabcolsep}{1.0pt}
  \begin{tabular*}{\textwidth}{@{\extracolsep{\fill}}lccccccc}
    \toprule
    Method & All PDMS $\uparrow$ & Log136 $\uparrow$ & NC/DAC/TTC/EP & Crashes (Rate) $\downarrow$ & Stat.\ (Cr.) & Mov.\ (Cr.) & Persist.\ (Cr.) \\
    \midrule
    TransFuser               & 76.48 & 76.67 & 91.41/92.78/83.14/72.55 & 622 (8.87\%)  & 68.40 (480) & 80.66 (142) & 65.96 (469) \\
    DiffusionDrive           & 79.16 & 79.95 & 92.84/95.15/82.72/76.14 & 513 (7.32\%)  & 68.72 (408) & 84.56 (105) & 66.00 (400) \\
    WoTE                     & 82.07 & 82.20 & 96.05/95.62/87.40/76.81 & 288 (4.11\%)  & 77.32 (184) & 84.53 (104) & 75.86 (176) \\
    DiffusionDriveV2         & 75.64 & 76.68 & 85.83/96.01/79.06/73.06 & 1{,}002 (14.29\%) & 55.60 (870) & 86.00 (132) & 51.83 (849) \\
    GTRS-Dense (V2-99)       & 82.73 & 83.29 & \textbf{98.54}/\textbf{96.93}/\textbf{95.83}/67.54 & \textbf{106} (\textbf{1.51\%}) & 74.24 (\textbf{44}) & \textbf{87.12} (\textbf{62}) & 72.96 (\textbf{41}) \\
    \midrule
    ClearDrive (Base Only)   & 83.51 & 83.36 & 96.11/95.88/90.01/77.44 & 280 (3.99\%)  & 79.19 (197) & 85.74 (83)  & 77.86 (192) \\
    ClearDrive (Ours)        & \textbf{85.54} & \textbf{85.36} & 97.77/95.88/94.11/\textbf{77.63} & 164 (2.34\%) & \textbf{85.17} (80) & 85.74 (84) & \textbf{84.60} (77) \\
    \midrule
    ClearDrive (3-Seed)      & 85.55$\pm$0.16 & 85.58$\pm$0.30 & 97.73/95.71/93.85/78.12 & 166.3$\pm$11.2 & 85.50$\pm$0.51 & 85.57$\pm$0.12 & 84.90$\pm$0.56 \\
    \bottomrule
  \end{tabular*}
  \end{footnotesize}
  \end{center}
  \vskip -0.1in
\end{table}

\clearpage
\section{Qualitative Examples}
\label{app:qualitative}

\begin{figure}[htbp]
  \centering
  \includegraphics[width=0.90\textwidth]{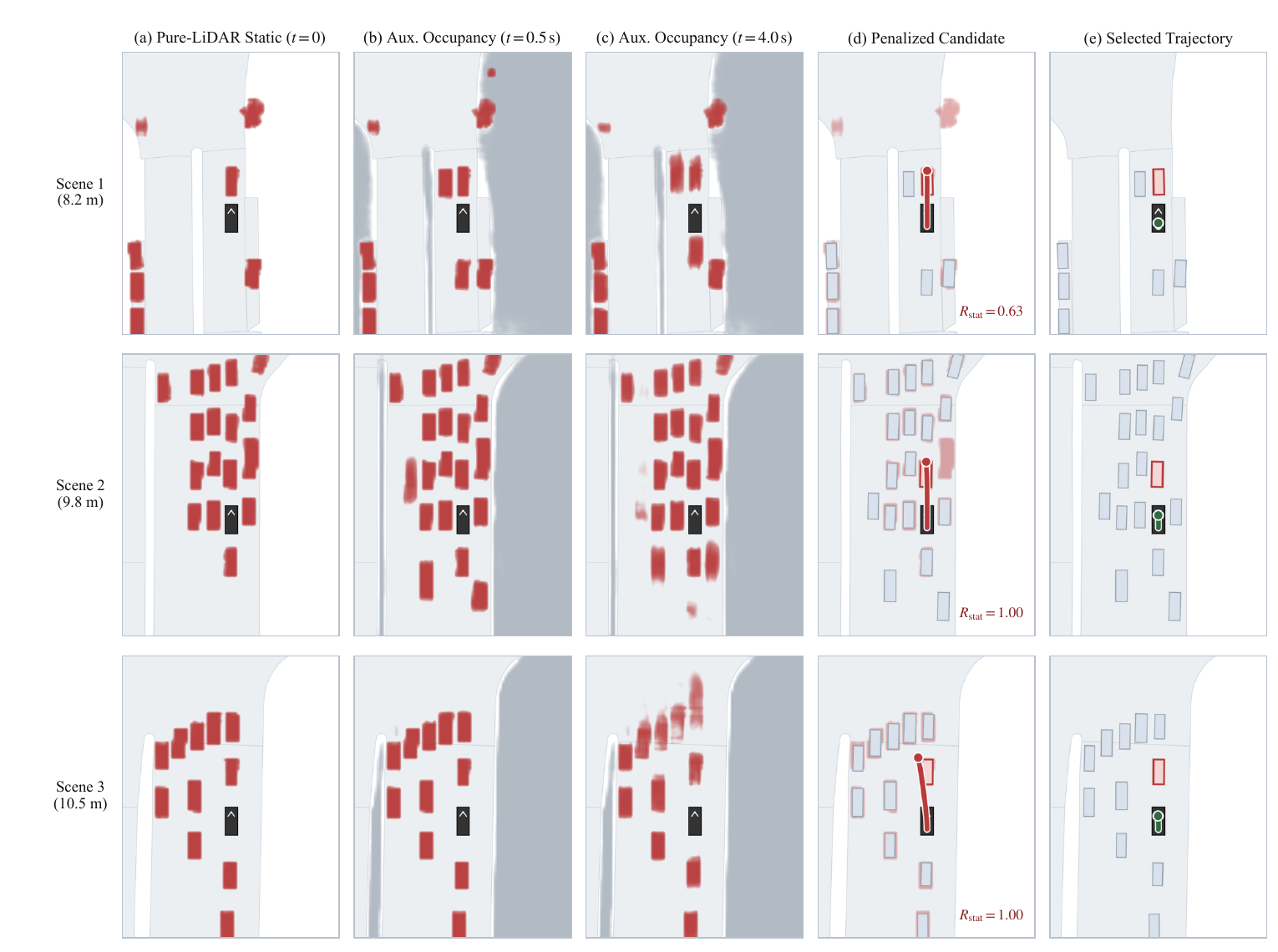}
  \caption{Internal BEV representations and candidate selection on the three unseen city traffic queues from \cref{fig:problem} under dimmed brake lights. (a) The camera-free 4-frame LiDAR branch isolates stationary queued vehicles at $t{=}0$ while ignoring moving traffic in adjacent lanes (for example, the passing vehicle to the left in Scene 1 and Scene 2). (b, c) During training, the auxiliary multi-step occupancy head predicts both moving agents and off-road regions (shaded gray) across $0.5$--$4.0$\,s, strengthening the shared BEV features before being removed at inference. (d) Candidate trajectories encroaching into the stationary lead vehicle (red box; gray boxes show neighboring vehicles and the dark rectangle with a white arrow marks the ego vehicle) receive high static risk ($R_{\text{stat}}{=}0.63$--$1.00$) and are suppressed. (e) ClearDrive selects a safe stopped trajectory behind each lead vehicle.}
  \label{fig:app_qualitative}
\end{figure}

\cref{fig:app_qualitative} visualizes ClearDrive's internal BEV predictions and candidate ranking on the three unseen traffic queues from \cref{fig:problem}. In all three scenes, the camera-free 4-frame LiDAR static branch cleanly isolates stationary vehicles while filtering out moving vehicles in neighboring lanes, and the training-free static penalty suppresses colliding candidates regardless of camera lighting.

\begin{figure}[htbp]
  \centering
  \includegraphics[width=0.96\textwidth]{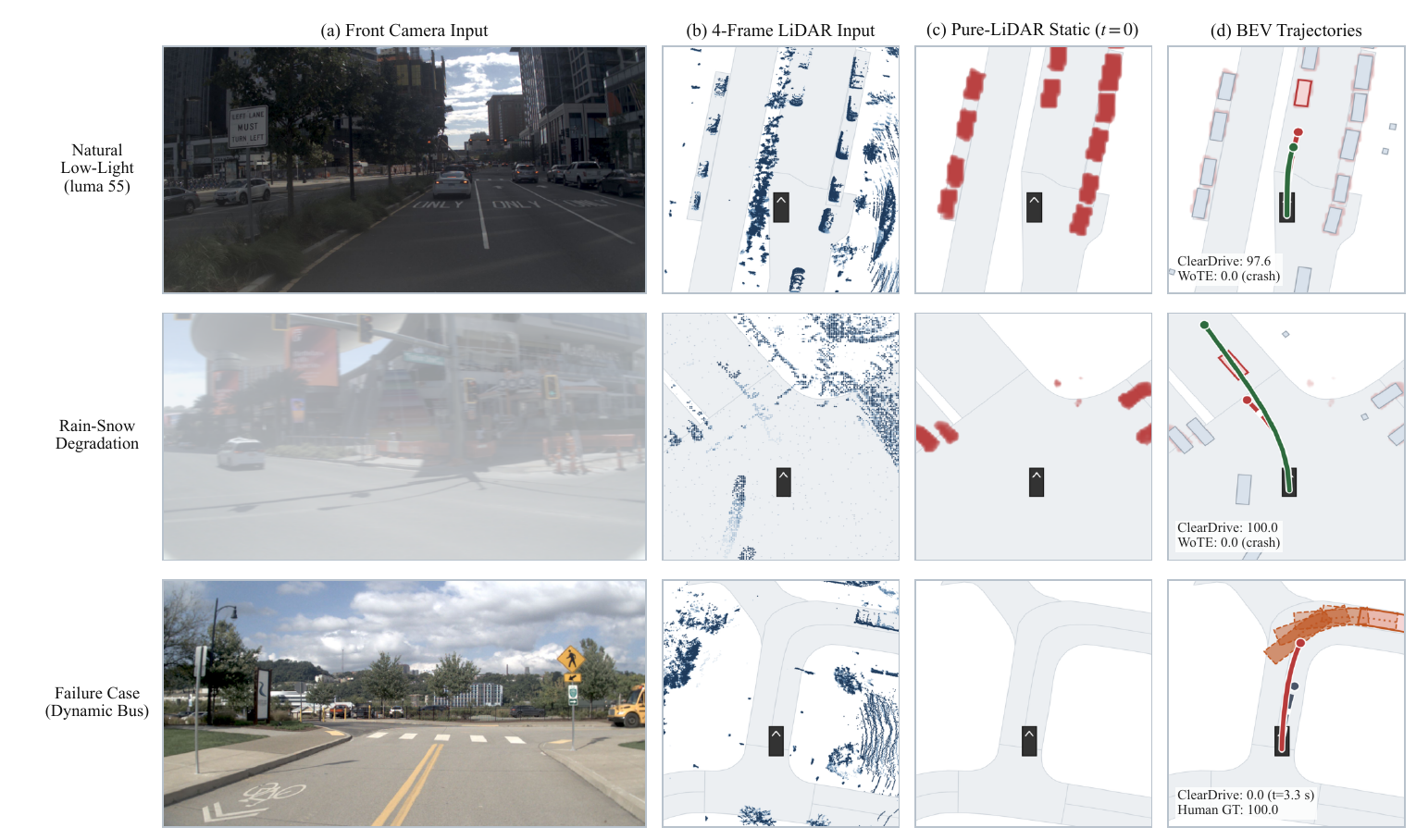}
  \caption{Additional unseen navtest scenarios covering natural low light, rain-snow degradation, and a dynamic failure case. Top row (unmodified natural low light, luminance 55.0, ego speed 6.1\,m/s): the pure-LiDAR static map accurately detects the stopped lead car and roadside parked vehicles; ClearDrive (green) brakes safely (12.1\,m, PDMS 97.6) while WoTE (red) rear-ends the stopped car (14.8\,m, PDMS 0.0). Middle row (rain-snow degradation with dense fog, blur, 30\% LiDAR dropout, and 2\% scatter noise): the pure-LiDAR static map ignores snow scatter and the moving lead van (red box shows the van's $t{=}0$ position as it clears the left turn); ClearDrive executes a clean left turn (33.0\,m, PDMS 100.0) while WoTE cuts inward and collides (17.8\,m, PDMS 0.0). Bottom row (failure case, dynamic crossing bus): a turning school bus enters from the right curve (orange dashed footprints over 0--4\,s, 16.1\,m displacement); because the bus is moving, the camera-free static map intentionally remains empty, and ClearDrive (red, 19.0\,m) collides at $t{=}3.3$\,s whereas human ground truth (dashed gray, 11.3\,m) yields early.}
  \label{fig:app_extra_cases}
\end{figure}

\clearpage
\cref{fig:app_extra_cases} shows three additional unseen navtest scenarios beyond daytime traffic queues, namely an unmodified natural low-light urban shadow (luminance 55.0), a rain-snow dual-sensor stress scene, and a representative dynamic failure case.

\emph{Failure-case analysis.} Across all 12{,}146 navtest scenes, ClearDrive's 120 remaining collisions (107 hard collisions) occur with ego in motion ($v_0 \ge 0.2$\,m/s) on 119 frames and stationary on only 1 frame (57 in the mid-horizon 0.1--3.5\,s and 63 in the late horizon 3.6--4.0\,s), with 18 involving agents initially beyond the $\pm$32\,m BEV grid boundary. As illustrated in the bottom row of \cref{fig:app_extra_cases}, this concentration reflects our deliberate design choice to restrict the camera-free static penalty to stationary obstacles ($v < 0.5$\,m/s) at $t{=}0$ so that dynamic maneuvers are not overly constrained. Extending camera-free geometric safety checks to fast-moving or crossing agents via 3D multi-frame velocity estimation is a promising direction for future work.

\clearpage
\section{Additional Diagnostic Audits}
\label{app:rebuttal_ext}

\subsection{Static-Branch Plug-In Transfer}
\label{app:plugin}

To test whether ClearDrive's gains can be reproduced simply by attaching our static penalty to existing baselines, we plug the exact same frozen 0.70M camera-free 4-frame LiDAR static branch and training-free multiplicative penalty (\cref{eq:static_penalty}) into official WoTE and DiffusionDriveV2 checkpoints without modifying any baseline weights. For both plug-in models, we verify exact zero trajectory discrepancy when $R_{\text{stat}}{=}R_{\text{ttc}}{=}0$ and exact zero output change in the static branch under zeroed or random-noise camera inputs.

\cref{tab:app_plugin_full} reports full results across 12{,}146 navtest scenes, 118-log traffic queues, 2{,}000-frame adverse-sensor stress tests, and isolated RTX~4090 FP32 runtime. Adding the 0.70M branch brings immediate zero-retraining gains to both baselines, lifting navtest PDMS by $+$0.34 for WoTE (cutting crashes from 190 to 156) and $+$0.30 for DiffusionDriveV2 (cutting crashes from 205 to 173) at only 1.14--1.97\,ms extra latency, while raising dimmed brake-light PDMS by $+$31.83 and $+$42.32 points. However, because the frozen multimodal backbones remain visually coupled, both plug-in models still suffer severe dimmed brake-light drops ($-$15.89 and $-$7.31, with 640 and 465 crashes vs.\ ClearDrive's 106), trail even unpenalized ClearDrive Base Only (71.00 PDMS, 351 crashes) under dimmed brake lights, lag ClearDrive by 7.4--9.6 points on camera blackout and rain-snow degradation, and retain 30--44\% more navtest collisions at 1.30--1.73$\times$ higher latency and 1.65--3.82$\times$ higher VRAM. Consistent with \cref{rem:decoupled_barrier}(iii), when unhardened multimodal base scores inflate past the finite static barrier, post-hoc checking alone cannot prevent collisions without training-time visual desensitization.

\begin{table}[htbp]
  \caption{Full plug-in transfer comparison adding our frozen 0.70M 4-frame LiDAR static branch to official WoTE and DiffusionDriveV2 checkpoints without retraining (unified exact single-trajectory scorer, isolated RTX~4090 FP32 latency in ms, VRAM in MiB; best complete-model values in bold).}
  \label{tab:app_plugin_full}
  \vskip 0.1in
  \begin{center}
  \begin{footnotesize}
  \setlength{\tabcolsep}{1.5pt}
  \begin{tabular*}{\textwidth}{@{\extracolsep{\fill}}lcccccccccc}
    \toprule
    Method & Param & Lat.\ & VRAM & navtest & Crash & Clean (118) & BL Dim ($\Delta$) & BL Cr. & Blackout & Rain-Snow \\
    \midrule
    WoTE (Original)             & 63.9M & 20.90 & 994.4  & 87.80 & 190 & 70.70 & 33.95 ($-$36.75) & 1{,}484 & 77.83 & 75.50 \\
    WoTE + Static Branch        & 64.6M & 22.04 & 1003.8 & 88.14 & 156 & 81.67 & 65.78 ($-$15.89) & 640     & 78.38 & 76.51 \\
    \midrule
    DiffusionDriveV2 (Original) & 93.2M & 27.40 & 433.6  & 90.47 & 205 & 39.33 & 25.75 ($-$13.58) & 1{,}811 & 78.64 & 74.77 \\
    DDv2 + Static Branch        & 93.9M & 29.37 & 433.2  & \textbf{90.77} & 173 & 75.38 & 68.07 ($-$7.31)  & 465     & 79.61 & 75.67 \\
    \midrule
    ClearDrive (Base Only)      & 55.2M & --    & --     & 89.61 & 130 & 72.60 & 71.00 ($-$1.60)  & 351     & 87.89 & 83.77 \\
    ClearDrive (Ours)           & \textbf{55.9M} & \textbf{16.95} & \textbf{262.7} & 89.68 & \textbf{120} & \textbf{82.02} & \textbf{82.43} ($+$0.41) & \textbf{106} & \textbf{87.96} & \textbf{83.91} \\
    \bottomrule
  \end{tabular*}
  \end{footnotesize}
  \end{center}
  \vskip -0.1in
\end{table}

\subsection{Lead-Vehicle Departure Split}
\label{app:depart}

To check whether enforcing stationary persistence over 4\,s induces hesitant starting when a traffic queue begins to move, we group both the 584 stationary ego frames in official navtest and all 2{,}571 original frames of our 118-log traffic-queue benchmark into three diagnostic subsets by actual 4\,s future motion (where lead and ego departures overlap and intermediate 1--2\,m creeps are excluded), namely lead-vehicle departure ($\text{lead disp}_{4\text{s}} > 2.0$\,m), ego ground-truth departure ($\text{ego GT disp}_{4\text{s}} > 2.0$\,m), and persistent stop (both $\le 1.0$\,m).

As shown in \cref{tab:app_departure}, on official navtest departure scenes ClearDrive achieves 95.38 PDMS on lead departure ($n{=}263$, 0 crashes, 8.17\,m travel vs.\ 8.22\,m human ground truth) and 94.26 on ego departure ($n{=}581$, 0 crashes, 8.43\,m vs.\ 8.30\,m human ground truth), outperforming WoTE (94.55 and 93.08) and WoTE + Static Branch (93.77 and 92.87) on both slices while maintaining zero collisions alongside Base Only (whereas GTRS-Dense at 94.59 and DDv2 + Static Branch at 95.39 incur 4 and 6 ego-departure crashes). Across the 118-log set, enabling the static penalty incurs only a modest conservative shift when a previously stopped lead car just begins accelerating ($-$1.24 PDMS vs.\ Base Only, while reducing crashes from 9 to 7 and matching human ego-departure travel at 5.28\,m vs.\ 5.36\,m), in exchange for raising persistent-stop performance ($n{=}1{,}828$) from 66.58 (269 crashes) to a best-in-class 80.02 PDMS (72 crashes, vs.\ 22.26--64.44 for all original baselines).

\begin{table}[htbp]
  \caption{Departure vs.\ persistent-stop breakdown on official navtest stationary frames ($N{=}584$, top) and clean 118-log traffic-queue frames ($N{=}2{,}571$, bottom). Format is PDMS / Crashes / mean 4\,s ego travel (m), with human ground-truth 4\,s travel at the bottom of each block.}
  \label{tab:app_departure}
  \vskip 0.1in
  \begin{center}
  \begin{footnotesize}
  \setlength{\tabcolsep}{2pt}
  \begin{tabular*}{\textwidth}{@{\extracolsep{\fill}}lccc}
    \toprule
    Method & Lead Dep.\ (PDMS / Cr. / m) & Ego GT Dep.\ (PDMS / Cr. / m) & Persistent Stop (PDMS / Cr. / m) \\
    \midrule
    \multicolumn{4}{l}{\emph{Official navtest stationary ego frames ($N{=}584$: $n{=}263$ lead dep., $n{=}581$ ego dep., $n{=}3$ persistent stop)}} \\
    TransFuser               & 96.38 / \textbf{0} / 8.47  & 92.98 / 2 / 8.57  & 19.44 / 2 / 4.00 \\
    DiffusionDrive           & 95.64 / \textbf{0} / 8.12  & 93.80 / 2 / 8.40  & 0.00 / 3 / 4.38 \\
    DiffusionDriveV2         & \textbf{97.24} / 2 / 9.77  & \textbf{96.55} / 3 / 10.80 & 0.00 / 3 / 7.50 \\
    GTRS-Dense (V2-99)       & 94.62 / 1 / 7.91  & 94.59 / 4 / 8.71  & 72.22 / \textbf{0} / 0.79 \\
    WoTE                     & 94.55 / 2 / 8.32  & 93.08 / 3 / 8.53  & 20.00 / 1 / 1.54 \\
    WoTE + Static Branch     & 93.77 / 3 / 8.14  & 92.87 / 3 / 8.44  & 53.33 / \textbf{0} / 1.03 \\
    DDv2 + Static Branch     & 94.13 / 5 / 8.69  & 95.39 / 6 / 10.17 & 0.00 / 3 / 2.13 \\
    ClearDrive (Base Only)   & 96.20 / \textbf{0} / 8.28  & 94.63 / \textbf{0} / 8.48  & 52.78 / 1 / 1.18 \\
    ClearDrive (Ours)        & 95.38 / \textbf{0} / 8.17  & 94.26 / \textbf{0} / 8.43  & \textbf{86.11} / \textbf{0} / 0.87 \\
    \emph{Human GT travel}   & \emph{-- / -- / 8.22} & \emph{-- / -- / 8.30} & \emph{-- / -- / 0.05} \\
    \midrule
    \multicolumn{4}{l}{\emph{Unfiltered 118-log clean queue frames ($N{=}2{,}571$: $n{=}358$ lead dep., $n{=}194$ ego dep., $n{=}1{,}828$ persistent stop)}} \\
    TransFuser               & 89.59 / 13 / 6.19 & 88.33 / 8 / 6.89  & 47.47 / 673 / 3.56 \\
    DiffusionDrive           & \textbf{90.87} / 10 / 5.58 & 89.55 / 6 / 6.47  & 47.59 / 570 / 3.38 \\
    DiffusionDriveV2         & 86.69 / 28 / 7.97 & 89.41 / 11 / 8.38 & 22.26 / 1{,}248 / 5.77 \\
    GTRS-Dense (V2-99)       & 80.08 / \textbf{5} / 3.74  & 83.09 / \textbf{3} / 5.29  & 63.14 / \textbf{13} / 0.53 \\
    WoTE                     & 90.40 / 10 / 5.51 & 89.81 / 4 / 6.55  & 64.44 / 223 / 2.60 \\
    WoTE + Static Branch     & 89.30 / 7 / 4.96  & 89.36 / 4 / 5.95  & 79.76 / 53 / 1.91 \\
    DDv2 + Static Branch     & 88.94 / 15 / 6.03 & 88.39 / 5 / 6.17  & 70.94 / 242 / 2.91 \\
    ClearDrive (Base Only)   & 89.68 / 9 / 5.13  & \textbf{90.47} / \textbf{3} / 5.89  & 66.58 / 269 / 2.37 \\
    ClearDrive (Ours)        & 88.44 / 7 / 4.55  & 88.59 / \textbf{3} / 5.28  & \textbf{80.02} / 72 / 1.83 \\
    \emph{Human GT travel}   & \emph{-- / -- / 2.49} & \emph{-- / -- / 5.36} & \emph{-- / -- / 0.02} \\
    \bottomrule
  \end{tabular*}
  \end{footnotesize}
  \end{center}
  \vskip -0.1in
\end{table}

\subsection{Moving-Vehicle False-Positive Audit}
\label{app:fp}

Finally, we audit all 12{,}146 navtest scenes to quantify how often the camera-free 4-frame LiDAR static branch misclassifies a moving vehicle as stationary and alters ClearDrive's top-1 trajectory selection (\cref{tab:app_fp_audit}). At the pixel level across all moving vehicles, the false-positive (FP) rate is 1.62\% under the training stationary threshold ($v_{\text{past}} \ge 0.5$\,m/s). At the planning level, the static penalty changes the top-1 candidate on only 241 of 12{,}146 frames (1.984\%), delivering a net gain of $+$3.49 PDMS and preventing 10 collisions on those switched frames. Under a broad moving-vehicle threshold ($v \ge 0.2$\,m/s), corridor or TTC hits on slow-creeping vehicles alter selection on 96 frames (0.790\%) and actually yield a net gain ($+$2.05 PDMS, preventing 5 collisions with creeping cars). Under the strict moving threshold ($v \ge 0.5$\,m/s), false-positive corridor hits alter only 26 frames (0.214\%, or 22 pure FP frames at 0.181\%), maintaining 100\% NC (zero crashes) with a negligible $-$0.011 PDMS impact across the full 12{,}146-frame benchmark.

\begin{table}[htbp]
  \caption{Audit of top-1 trajectory switches and moving-vehicle false positives (FP) induced by ClearDrive's camera-free static penalty across all 12{,}146 navtest scenes (Base Only vs.\ ClearDrive).}
  \label{tab:app_fp_audit}
  \vskip 0.1in
  \begin{center}
  \begin{footnotesize}
  \setlength{\tabcolsep}{2pt}
  \begin{tabular*}{\textwidth}{@{\extracolsep{\fill}}lccccccc}
    \toprule
    Navtest Subset & Frames & Share & Base PDMS / Cr. & ClearDrive PDMS / Cr. & $\Delta$PDMS & $\Delta$EP & $\Delta$Cr. \\
    \midrule
    All navtest scenes                           & 12{,}146 & 100.0\% & 89.61 / 130 & 89.68 / 120 & $+$0.07 & $-$0.02 & $-$10 \\
    All top-1 switched frames (Base $\neq$ Full) & 241      & 1.984\% & 86.18 / 13  & 89.67 / 3   & $+$3.49 & $-$1.24 & $-$10 \\
    Switched, moving ego ($v_0 \ge 0.2$\,m/s)    & 195      & 1.605\% & 84.07 / 12  & 88.96 / 3   & $+$4.89 & $-$0.17 & $-$9  \\
    Switched, stationary ego ($v_0 < 0.2$\,m/s)  & 46       & 0.379\% & 95.13 / 1   & 92.71 / 0   & $-$2.42 & $-$5.81 & $-$1  \\
    \midrule
    Corridor hit on moving car ($v \ge 0.2$\,m/s)& 96       & 0.790\% & 90.06 / 5   & 92.11 / 0   & $+$2.05 & $-$0.91 & $-$5  \\
    Pure FP hit ($v \ge 0.2$, no true static)    & 85       & 0.700\% & 90.53 / 4   & 92.44 / 0   & $+$1.91 & $-$1.52 & $-$4  \\
    Corridor hit on moving car ($v \ge 0.5$\,m/s)& 26       & 0.214\% & 96.64 / 0   & 91.50 / 0   & $-$5.14 & $-$4.64 & 0     \\
    Pure FP hit ($v \ge 0.5$, no true static)    & 22       & 0.181\% & 97.41 / 0   & 93.32 / 0   & $-$4.09 & $-$5.27 & 0     \\
    \bottomrule
  \end{tabular*}
  \end{footnotesize}
  \end{center}
  \vskip -0.1in
\end{table}

\subsection{Empirical Verification of Remark 4.1(iii)}
\label{app:barrier}

To test \cref{rem:decoupled_barrier}(iii) quantitatively, we record per-candidate base scores $S_i^{\text{base}}$, static risks $(R_{\text{stat},i}, R_{\text{ttc},i})$, NC barriers $B_u = w_2 \log((1 - \alpha_{\text{stat}} R_{\text{stat},u})^{-1})$, and total score penalties $\Delta P_u = S_u^{\text{base}} - S_u$ across all 2{,}571 dimmed brake-light frames (118 logs) for both WoTE + Static Branch (Plug-in) and ClearDrive, which share identical log-PDM scoring weights ($w_2{=}0.5$, $\alpha_{\text{stat}}{=}0.90$, $\alpha_{\text{ttc}}{=}0.60$). On each frame containing both blocked ($R_{\text{stat}} > 0$) and clear ($R_{\text{stat}}{=}R_{\text{ttc}}{=}0$) candidates, we measure the base-score inflation $\Delta S^{\text{base}} = S_u^{\text{base}} - S_s^{\text{base}}$ between the top-scoring blocked candidate $u$ and top-scoring clear candidate $s$.

\begin{figure}[htbp]
  \centering
  \includegraphics[width=0.98\textwidth]{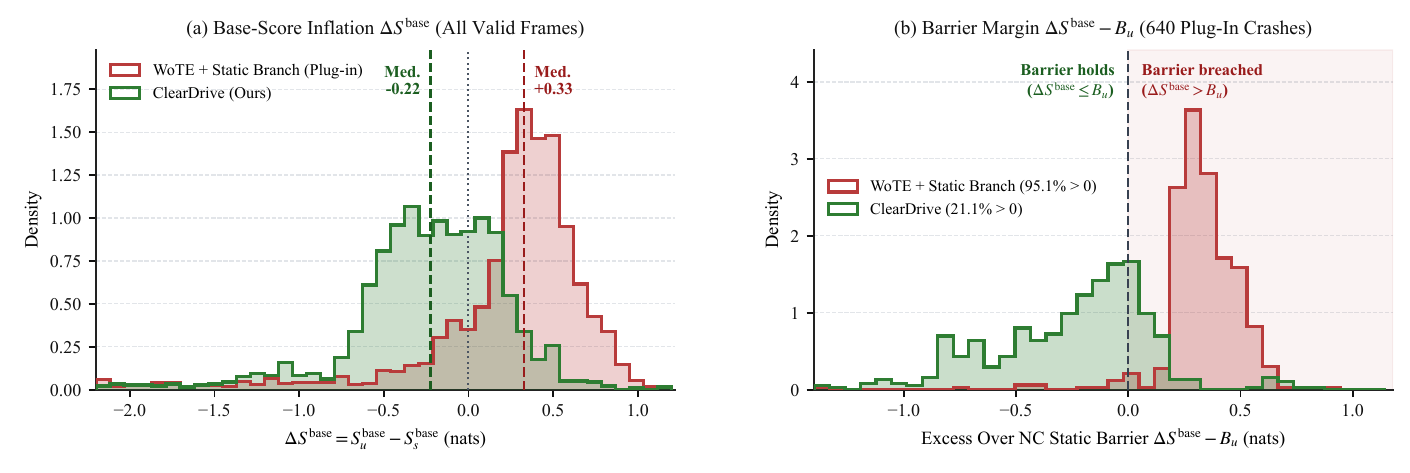}
  \caption{Empirical verification of \cref{rem:decoupled_barrier}(iii) on 118-log dimmed brake lights ($N{=}2{,}571$). (a) Across all valid paired frames, ClearDrive shifts base-score inflation $\Delta S^{\text{base}}$ from a positive median ($+$0.33 for WoTE + Static Branch) to negative ($-$0.22). (b) On the 640 plug-in crash frames, visually unhardened base scores breach the finite static barrier ($\Delta S^{\text{base}} - B_u > 0$) on 95.1\% of valid scenes, whereas ClearDrive keeps 78.9\% safely within the NC barrier (and 94.2\% within the full penalty).}
  \label{fig:app_barrier}
\end{figure}

As summarized in \cref{tab:app_barrier} and \cref{fig:app_barrier}, the pure-LiDAR static map already covers 93.75\% of the 640 remaining WoTE + Static Branch crashes (only 40 frames have $R_{\text{stat}}{=}0$ on the selected trajectory $k^\star$, and 146 lack any fully clear candidate $s$); on the remaining 454 of 640 crashes (70.94\%), the selected blocked trajectory $k^\star$ outranks the best clear candidate $s$ because its base score inflates past the full static penalty ($S_{k^\star}^{\text{base}} - S_s^{\text{base}} > \Delta P_{k^\star} \ge B_{k^\star}$). Evaluating the fixed highest base-score blocked candidate $u = \arg\max_{R_{\text{stat}}>0} S_i^{\text{base}}$ across all valid paired frames (\cref{tab:app_barrier}, bottom), ClearDrive shifts median $\Delta S^{\text{base}}$ from $+$0.33 to $-$0.22 and cuts $B_u$ breaches by 3.3$\times$ (61.62\% to 18.78\%, and 62.66\% to 18.93\% on the 2{,}145 shared valid frames) and $\Delta P_u$ breaches from 27.78\% to 5.28\%; checking whether any blocked candidate outranks all clear candidates likewise drops 5.3$\times$ (35.46\% to 6.64\%). On the 640 plug-in crash frames, WoTE + Static Branch's top base-score blocked candidate $u$ breaches $B_u$ on 95.10\% and $\Delta P_u$ on 83.27\% (408 of 490 valid paired frames, median $\Delta S^{\text{base}}{=}{+}0.61$), whereas ClearDrive keeps median $\Delta S^{\text{base}}$ negative ($-$0.08) and lowers full-penalty breaches by 14.4$\times$ (83.27\% to 5.78\%, and 95.02\% to 22.82\% for $B_u$ across the 482 shared crash frames).

\begin{table}[htbp]
  \caption{Empirical verification of \cref{rem:decoupled_barrier}(iii) on all 2{,}571 dimmed brake-light frames (118 logs). Top: crash decomposition on the selected crashing trajectory $k^\star$ for WoTE + Static Branch (640 crashes) vs.\ ClearDrive (106 crashes). Bottom: base-score inflation $\Delta S^{\text{base}} = S_u^{\text{base}} - S_s^{\text{base}}$ and barrier breach rates for the highest base-score blocked candidate $u$ across all valid paired frames and the 640 plug-in crash frames (excluding TTC-only candidates from both clear and blocked sets).}
  \label{tab:app_barrier}
  \vskip 0.1in
  \begin{center}
  \begin{footnotesize}
  \setlength{\tabcolsep}{1.8pt}
  \begin{tabular*}{\textwidth}{@{\extracolsep{\fill}}lcccccccc}
    \toprule
    Subset & Model & Valid / Cr. & Mean $\Delta S^{\text{base}}$ & Med.\ $\Delta S^{\text{base}}$ & P90 & Mean $B_u$ & Breach $B_u$ & Breach $\Delta P_u$ \\
    \midrule
    \multicolumn{9}{l}{\emph{Selected-trajectory crash attribution on dimmed brake lights (breach on $k^\star$ / uncovered $R_{\text{stat},k^\star}{=}0$ / no clear cand.)}} \\
    118-Log Dim & WoTE + Static Branch & 640 Cr. & \multicolumn{6}{c}{454 breach (70.94\%) \,/\, 40 uncovered (6.25\%) \,/\, 146 no clear cand.\ (22.81\%)} \\
    118-Log Dim & ClearDrive (Ours)    & 106 Cr. & \multicolumn{6}{c}{43 breach (40.57\%) \,/\, 23 uncovered (21.70\%) \,/\, 40 no clear cand.\ (37.74\%)} \\
    \midrule
    All valid   & WoTE + Static Branch & 2{,}225 & $-$0.06 & $+$0.33 & $+$0.68 & 0.22 & 61.62\% & 27.78\% \\
    All valid   & ClearDrive (Ours)    & 2{,}274 & \textbf{$-$0.50} & \textbf{$-$0.22} & \textbf{$+$0.24} & 0.12 & \textbf{18.78\%} & \textbf{5.28\%} \\
    \midrule
    640 Cr.\ set& WoTE + Static Branch & 490     & $+$0.58 & $+$0.61 & $+$0.82 & 0.27 & 95.10\% & 83.27\% \\
    640 Cr.\ set& ClearDrive (Ours)    & 554     & \textbf{$-$0.14} & \textbf{$-$0.08} & \textbf{$+$0.28} & 0.15 & \textbf{21.12\%} & \textbf{5.78\%} \\
    \bottomrule
  \end{tabular*}
  \end{footnotesize}
  \end{center}
  \vskip -0.1in
\end{table}

\end{document}